\documentclass[10pt,twocolumn,letterpaper]{article}

\usepackage[pagenumbers]{cvpr}

\ifdefined\XeTeXversion
  \usepackage[OT1]{fontenc}
\fi
\usepackage{algorithm}
\usepackage{algpseudocode}
\AtBeginDocument{\crefname{algorithm}{Alg.}{Algs.}\Crefname{algorithm}{Algorithm}{Algorithms}}
\usepackage{multirow}
\usepackage{colortbl}
\usepackage{bm}
\usepackage{microtype}
\usepackage{pifont}            %
\makeatletter
\@ifundefined{@defaultunitsset}{%
  \def\@defaultunitsset#1#2#3{\@defaultunits#1\dimexpr#2#3\relax\relax\@nnil}%
  \long\gdef\put(#1,#2)#3{%
    \@killglue
    \@defaultunitsset\@tempdimc{#2}\unitlength
    \raise\@tempdimc
    \hb@xt@\z@{%
      \@defaultunitsset\@tempdimc{#1}\unitlength
      \kern\@tempdimc
      #3\hss}%
    \ignorespaces}%
}{}
\makeatother
\makeatletter\@namedef{ver@everyshi.sty}{2001/05/15}\makeatother
\usepackage{tikz}
\usetikzlibrary{arrows.meta}

\definecolor{careline}{HTML}{2F6FB0}
\definecolor{carefill}{HTML}{DCE9F6}
\definecolor{scaleline}{HTML}{7B4EA3}
\definecolor{scalefill}{HTML}{E9E0F3}

\newcommand{\method}{CaRe\xspace}
\newcommand{\methodlight}{CaRe-L\xspace}

\newcommand{\sprompt}{S-Prompt\xspace}
\newcommand{\soyo}{SOYO\xspace}
\newcommand{\hide}{HiDe-Prompt\xspace}
\newcommand{\ranpac}{RanPAC\xspace}
\newcommand{\oh}{OfficeHome\xspace}
\newcommand{\cddb}{CDDB-Hard\xspace}
\newcommand{\dn}{DomainNet\xspace}
\newcommand{\core}{CORe50\xspace}

\DeclareMathOperator*{\argmin}{arg\,min}
\DeclareMathOperator*{\argmax}{arg\,max}
\newcommand{\R}{\mathbb{R}}

\newcommand{\Y}{\mathcal{Y}}
\newcommand{\D}{\mathcal{D}}
\newcommand{\bx}{\bm{x}}
\newcommand{\bz}{\bm{z}}
\newcommand{\bmu}{\bm{\mu}}
\newcommand{\bSigma}{\bm{\Sigma}}

\newsavebox{\suppcosttable}

\definecolor{cvprblue}{rgb}{0.21,0.49,0.74}
\usepackage[pagebackref,breaklinks,colorlinks,allcolors=cvprblue]{hyperref}
\AtBeginDocument{\crefname{appendix}{Sec.}{Secs.}\crefname{subappendix}{Sec.}{Secs.}\Crefname{appendix}{Section}{Sections}\Crefname{subappendix}{Section}{Sections}}

\newcommand{\suppref}[1]{\ref{#1}}
\newcommand{\suppsec}[1]{Supp. Sec.~\suppref{#1}}
\newcommand{\supptab}[1]{Supp. Table~\suppref{#1}}
\newcommand{\suppfig}[1]{Supp. Fig.~\suppref{#1}}
\newcommand{\suppeq}[1]{Supp. Eq.~(\suppref{#1})}
\newcommand{\supptabrange}[2]{Supp. Tables~\suppref{#1}--\suppref{#2}}

\title{Beyond Routing: Calibrated Class Evidence from Frozen Features\\for Rehearsal-Free Domain-Incremental Learning}

\author{Gyutae Oh \qquad Hyunmin Kong \qquad Jitae Shin\thanks{Corresponding author.}\\
Department of Electrical and Computer Engineering,\\
Sungkyunkwan University, \\
Suwon 16419, Republic of Korea\\
{\tt\small \{alswo740012, khm1754\}@g.skku.edu, jtshin@skku.edu}
}

\begin{document}
\maketitle
\begin{abstract}
We study module-based methods for rehearsal-free domain-incremental learning (DIL) that freeze a pre-trained backbone and learn domain-conditioned prompt modules.
To route an image to a module, a selector uses features from a query encoder (QE), the same frozen backbone evaluated without prompts. Only the selected module predicts the class: select-then-read.
Across four such methods and three benchmarks, most errors occur after correct routing in eleven of twelve settings. A linear classifier over (domain, class) pairs, trained from stored class statistics of QE features, correctly classifies 20--71\% of the images these methods misclassify. Thus, the QE feature already computed for routing can also support class prediction.
We propose \method (Calibrated Readout) and its lightweight variant, \methodlight. \method uses this classifier, the observer, to weight modules by domain and multiplies their mixture by the observer's class posterior.
Temperatures fitted on newest-domain validation images set the weight of this class evidence.
Without module retraining, \method improves mean final accuracy in all twelve settings, by $3.2$ points on average over each method's own readout and $2.2$ over the observer alone.
The single-module \methodlight stays within $0.3$ points of \method across these settings while retaining select-then-read's two-encoder-pass budget.
On the held-out \core benchmark, \method improves final accuracy on unseen sessions in all twenty runs. On trained sessions, five-seed mean accuracy changes by $-0.4$ to $+0.3$ points.
\end{abstract}

\section{Introduction}
\label{sec:intro}

A deployed recognition model must recognise familiar classes under new visual conditions: product photos after clip art, or forgeries from a new image generator.
In domain-incremental learning (DIL), domains arrive sequentially with a fixed label space. After each stage, the model must classify images from all seen domains~\cite{vandeven2022three}.
When earlier data cannot be stored, a common approach freezes a pre-trained backbone and learns prompts, small sets of parameters that adapt its image features~\cite{wang2022sprompt,wang2025soyo,wang2023hide,li2026hash}.
A module pairs a domain's prompt configuration with a classification head, which converts the adapted features into class scores.

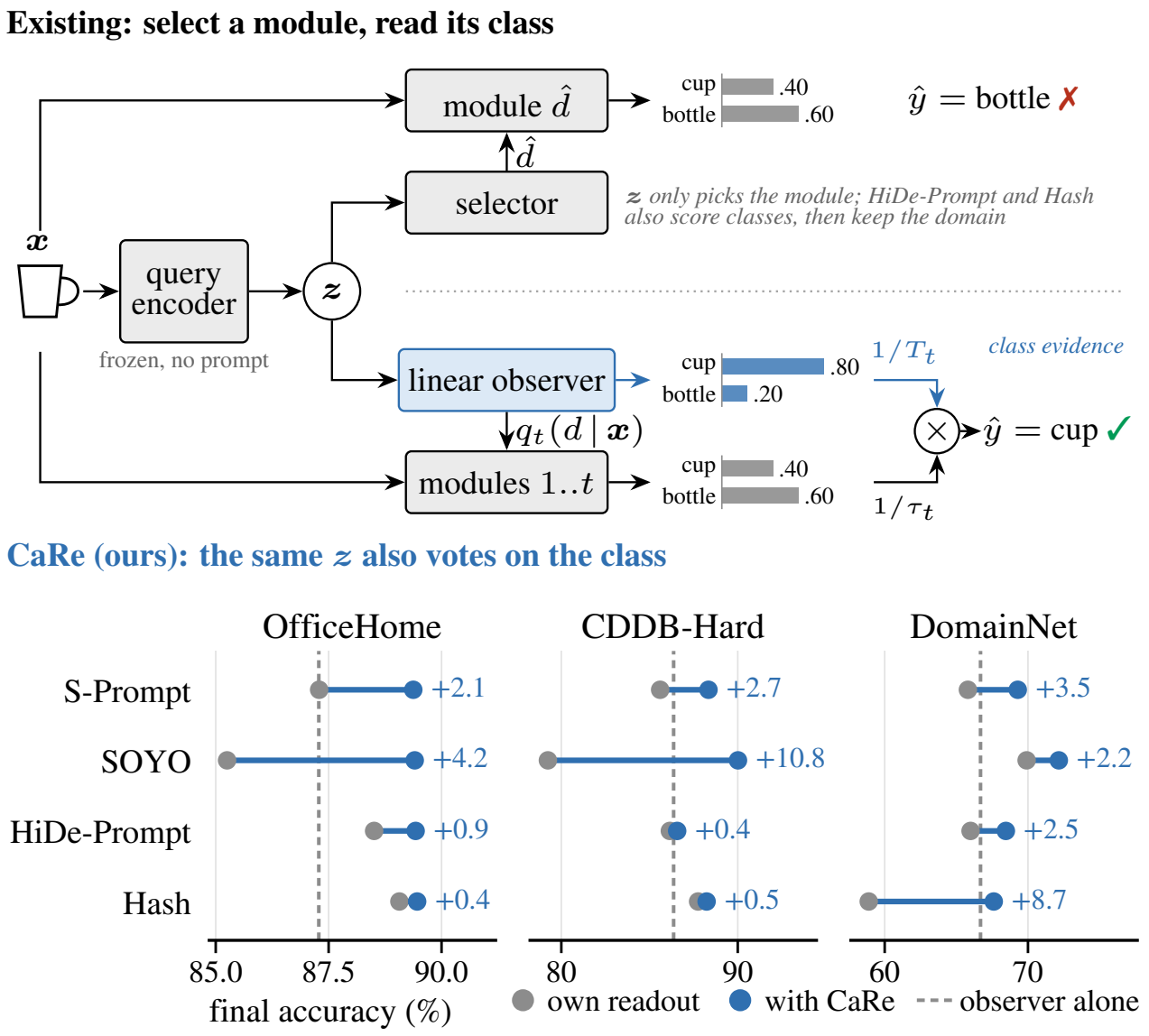
\begin{figure}[t]
    \centering
    \resizebox{\linewidth}{!}{\begin{tikzpicture}[x=1cm,y=1cm,font=\scriptsize,>={Stealth[length=1.5mm,width=1.2mm]},line width=.45pt,
    box/.style={draw,rounded corners=1.2pt,minimum height=4.6mm,minimum width=15mm,inner xsep=2pt,inner ysep=1pt,align=center},
    frz/.style={box,fill=black!8},
    new/.style={box,fill=carefill,draw=careline},
    lbl/.style={inner sep=1.5pt},
    cls/.style={anchor=east,inner sep=1pt,font=\tiny},
    val/.style={anchor=west,inner sep=1pt,font=\tiny},
    title/.style={font=\scriptsize\bfseries,anchor=west,inner sep=0pt}]
  \providecommand{\carebars}[5]{%
    \node[cls] at (#1,#2+0.1) {cup};
    \node[cls] at (#1,#2-0.1) {bottle};
    \fill[#5] (#1,#2+0.04) rectangle ++(#3*0.0095,0.12);
    \fill[#5] (#1,#2-0.16) rectangle ++(#4*0.0095,0.12);
    \node[val] at (#1+#3*0.0095,#2+0.1) {.#3};
    \node[val] at (#1+#4*0.0095,#2-0.1) {.#4};
    \draw[black!45,line width=.3pt] (#1,#2-0.2) -- (#1,#2+0.2);}
  \begin{scope}[shift={(0.28,0)}]
    \draw[line width=.55pt,fill=white] (-0.16,0.19) -- (-0.12,-0.19) -- (0.12,-0.19) -- (0.16,0.19) -- cycle;
    \draw[line width=.55pt] (0.145,0.1) .. controls (0.33,0.11) and (0.33,-0.11) .. (0.13,-0.1);
    \node[inner sep=1pt] at (-0.02,0.36) {$\bx$};
  \end{scope}
  \node[frz,minimum width=9.5mm,minimum height=7.6mm] (f) at (1.35,0) {query\\[-1.5pt]encoder};
  \node[font=\tiny,anchor=north,inner sep=1pt,text=black!60] at (1.35,-0.4) {frozen, no prompt};
  \node[circle,draw,inner sep=0.5pt,minimum size=4.2mm] (z) at (2.45,0) {$\bz$};
  \draw[->] (0.6,0) -- (f);
  \draw[->] (f) -- (z);
  \draw[black!35,densely dotted] (3.0,0) -- (8.35,0);
  \node[title] at (0.02,1.98) {Existing: select a module, read its class};
  \node[frz] (sel) at (3.75,0.66) {selector};
  \node[frz] (mod) at (3.75,1.42) {module $\hat d$};
  \draw[->] (z) |- (sel);
  \draw[->] (0.28,0.45) |- (mod);
  \draw[->] (sel) -- node[right,lbl] {$\hat d$} (mod);
  \carebars{5.35}{1.42}{40}{60}{black!40}
  \draw[->] (mod) -- (4.82,1.42);
  \node[anchor=west,inner sep=0pt] (y1) at (6.72,1.42) {$\hat y=$ bottle \textcolor{BrickRed}{\ding{55}}};
  \node[anchor=west,align=left,font=\tiny\itshape,text=black!60,inner sep=0pt] at (4.62,0.62)
      {$\bz$ only picks the module; \hide and Hash\\[-1.5pt]also score classes, then keep the domain};
  \node[title,text=careline] at (0.02,-1.98) {\method (ours): the same $\bz$ also votes on the class};
  \node[new] (obs) at (3.75,-0.66) {linear observer};
  \node[frz] (mods) at (3.75,-1.42) {modules $1..t$};
  \draw[->] (z) |- (obs);
  \draw[->] (0.28,-0.45) |- (mods);
  \draw[->] (obs) -- node[right,lbl] {$q_t(d\,|\,\bx)$} (mods);
  \carebars{5.35}{-0.66}{80}{20}{careline!80}
  \carebars{5.35}{-1.42}{40}{60}{black!40}
  \draw[->,careline] (obs) -- (4.82,-0.66);
  \draw[->] (mods) -- (4.82,-1.42);
  \node[circle,draw,inner sep=0pt,minimum size=3.3mm] (prod) at (6.95,-1.04) {$\times$};
  \draw[->,careline] (6.48,-0.66) -| (prod.north);
  \draw[->] (6.48,-1.42) -| (prod.south);
  \node[anchor=south,text=careline,lbl,font=\tiny] at (6.72,-0.62) {${}^{1/T_t}$};
  \node[anchor=north,lbl,font=\tiny] at (6.72,-1.46) {${}^{1/\tau_t}$};
  \node[anchor=west,inner sep=0pt] (y2) at (7.28,-1.04) {$\hat y=$ cup \textcolor{ForestGreen}{\ding{51}}};
  \draw[->] (prod) -- (y2);
  \node[anchor=east,font=\tiny\itshape,text=careline,inner sep=0pt] at (8.35,-0.4) {class evidence};
\end{tikzpicture}}\\[7pt]
    \includegraphics[width=\linewidth]{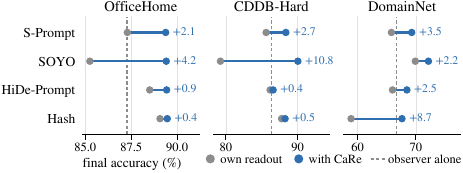}
    \caption{\textbf{The readout problem.} Top: the query encoder (QE), the frozen backbone without prompts, provides $\bz$ to select a module; only that module predicts the class. \method's observer reuses $\bz$ for domain weights and class evidence; source temperatures are fitted on newest-domain validation images. Bars are illustrative. Bottom: final accuracy for each method's own readout, \method and the observer alone (test, mean of 5 seeds; x-axes differ).}
    \label{fig:teaser}
\end{figure}

These methods first choose a domain-specific module to classify each test image without knowing its domain.
The query encoder (QE) runs the same frozen backbone without prompts, producing a prompt-free feature unaffected by module learning.
A selector uses this feature to route the image to one module; only the selected module predicts the class (\cref{fig:teaser}, top).
This select-then-read rule is a readout: it converts module outputs into a class prediction.
Research has improved module learning and selection~\cite{wang2023hide,wang2025soyo,li2026hash}.

Yet classification errors remain after correct routing.
For example, the correct module may misclassify a clip-art cup as ``bottle''.
If the QE feature retains information distinguishing cups from bottles, it could also help determine the class.
In the methods we evaluate, however, QE features inform the class prediction only through module selection.

In eleven of the twelve method--benchmark settings, 60--94\% of errors occur after correct routing (\cref{fig:empirical}a; \cref{sec:loss}).
We probe the same QE feature for complementary class evidence with an auxiliary linear classifier, the observer.
It is trained on Gaussian features sampled from every learned domain's stored class means and covariances.
Summing its (domain, class) probabilities over classes yields domain weights; summing over domains yields the class posterior used as class evidence.
The observer alone correctly classifies 20--71\% of the images misclassified by the methods' own readouts.
Even with the true domain given, multiplying this evidence into the corresponding module prediction improves final accuracy in eleven of the twelve settings.
These domain-conditioned and prompt-free predictions make complementary errors, motivating their combination.
The selectors of \hide and Hash already produce class scores; reusing these, with no new observer or fitted scalar, also improves stage-averaged accuracy (AvgACC; \cref{sec:exp-ablation}).

\sprompt and \soyo, however, have domain-only selectors.
To use QE class evidence across both selector types, we propose two readouts: \method (Calibrated Readout) and its lightweight variant, \methodlight.
Both use the observer's class evidence, leaving the backbone and learned modules fixed.
\method combines class evidence with the observer-weighted mixture of all learned modules.
As \method's inference cost grows with the number of domains, \methodlight instead runs one observer-selected module and combines its prediction with the same evidence.
This retains select-then-read's two-encoder-pass budget: one QE pass and one prompted pass.

Confidence scales differ across methods and benchmarks. Our protocol sets the evidence weight, the relative weight of class evidence, at each stage using newest-domain validation images and applies it across all learned domains. A weight fitted directly on these images can be zero, which discards the evidence.
Both readouts instead fit a temperature for each source (module prediction and class evidence)~\cite{kumar2022calibrated} and multiply the tempered posteriors as a product of experts~\cite{hinton2002poe}.
The ratio of the two temperatures is the evidence weight (\cref{sec:readout,sec:exp-calibration}).

Across \sprompt, \soyo, \hide and Hash~\cite{wang2022sprompt,wang2025soyo,wang2023hide,li2026hash} on \oh, \cddb and \dn~\cite{venkateswara2017officehome,li2023cddb,peng2019domainnet}, \method improves mean final accuracy in all twelve settings (\cref{fig:teaser}, bottom), by $3.2$ points on average over each method's own readout and $2.2$ over the observer alone.
\methodlight stays within $0.3$ points of \method across these twelve settings.
On the held-out \core benchmark, \method improves unseen-session final accuracy in all twenty runs (mean gains of $0.8$--$6.7$ points per method). On trained sessions, where the baselines reach $96$--$98\%$, five-seed mean AvgACC and final accuracy change by $-0.4$ to $+0.3$ points (\cref{sec:exp-heldout}).

\begin{samepage}
Our contributions are as follows:
\begin{itemize}[leftmargin=*,nosep]
    \item We show that most errors occur after correct routing in eleven of twelve settings and that QE class evidence complements modules even with the true domain given.
    \item We provide \method, a QE-based readout for selectors with or without class scores. Fitting the evidence weight alone on newest-domain images discards the evidence when modules are over-confident (zero in 119 of 120 DomainNet fits); per-source temperatures avoid this collapse and set the evidence weight.
    \item \methodlight nearly matches the full readout across the twelve primary settings at the baseline encoder-pass budget. We evaluate both on four methods, three primary benchmarks and a held-out one, with routing, existing class-score and ensemble controls.
\end{itemize}
\end{samepage}

\section{Related Work}
\label{sec:related}

\paragraph{Rehearsal-free DIL on pre-trained backbones.}
Continual learning with pre-trained models spans prompt adaptation, representation-based classifiers and model mixtures~\cite{zhou2024ptmsurvey}.
Prior work controls interference through prompt pools, shared and task-specific prompts, composition, or parameter consolidation~\cite{wang2022l2p,wang2022dualprompt,smith2023coda,kim2024osprompt,xu2025kaprompt,zhou2025duct}.
We study domain-conditioned prompt routes. \sprompt~\cite{wang2022sprompt} learns a prompt and head per domain, selecting a route by the nearest $k$-means centre in prompt-free feature space.
\soyo~\cite{wang2025soyo} trains its selector on features replayed from per-domain Gaussian mixtures.
In the evaluated DIL implementations, \hide~\cite{wang2023hide} and Hash~\cite{li2026hash} select a route from prompt-free features with a classifier over (domain, class) pairs, which they align using stored Gaussian statistics.
All four predict the class using only the selected module.
HEDP~\cite{feng2026hedp} and BPG~\cite{wang2026bpg} mix modules using energy--distance and feature-distance weights, respectively. BPG prunes low-confidence domains before mixing logits. Neither directly adds prompt-free class evidence. We compare BPG's inference rule on the same modules (\cref{tab:ablation}; \supptab{tab:supp-ablation-final}); full HEDP also changes baseline training through energy regularisation. A concurrent submission~\cite{anon2027routing} proposes an evaluation protocol for prompt updates; we propose a readout.

\paragraph{Classifiers on frozen features.}
Frozen pre-trained features also support strong continual-learning classifiers, including nearest class mean and its first-stage-adapted variants~\cite{zhou2024aper}, Mahalanobis classifiers with shrunk class covariances~\cite{goswami2023fecam}, and ridge regression on random projections~\cite{mcdonnell2023ranpac}.
Other methods use stored statistics to re-align classifiers after sequential training~\cite{zhang2023slca,wang2023hide}; in the select-then-read methods we evaluate, the statistics-based classifier on prompt-free features only selects the module.
We instead multiply the class posterior of such a classifier, our observer, into fixed module predictions, whose errors it complements.

\paragraph{Combining predictors and calibration.}
WiSE-FT~\cite{wortsman2022wiseft} interpolates zero-shot and fine-tuned parameters for robustness under shift. \method combines fixed domain-conditioned module predictions with a statistics-based class posterior from the shared QE feature.
Ensembles of a general and a specialised predictor have been used in continual learning with entropy-based or maximum rules~\cite{zhao2024safe,gao2023lae}.
Temperature scaling addresses over-confidence~\cite{guo2017calibration}, which increases under distribution shift~\cite{ovadia2019trust}.
Kumar \etal~\cite{kumar2022calibrated} show that calibrating models on in-distribution data before ensembling recovers accuracy lost under shift.
Under our rehearsal-free protocol, calibration has access only to the newest domain at each stage. We study this constraint while adding the routing feature's class evidence directly to the readout.

\section{The Readout Problem in DIL}
\label{sec:problem}

\subsection{Domain-incremental learning}
\label{sec:dil}
\paragraph{Setting.}
A learner receives $N$ domains one at a time.
They share a label space $\Y$ of $C$ classes, but their image distributions differ (\eg the same 65 objects depicted as art, clip art, product photos and real photos).
At stage $t$, only the training images $\D_t$ and validation images $\mathcal{V}_t$ of domain $t$ are available.
We study the rehearsal-free setting: no earlier-domain images are stored for training or validation.
After stage $t$, the learner must classify test images from every domain $1,\dots,t$ without knowing their domains~\cite{vandeven2022three}.

\paragraph{Metrics.}
AvgACC averages seen-domain accuracy across stages; Final measures it after the last stage.
Average forgetting (AvgF; lower is better) measures earlier domains' best-to-final accuracy drops.
Accuracies and image fractions give domains equal weight (definitions: \suppsec{sec:supp-metrics}).

\subsection{Module-based methods select, then read}
\label{sec:twostep}
\begin{figure*}[t]
    \centering
    \includegraphics[width=\textwidth]{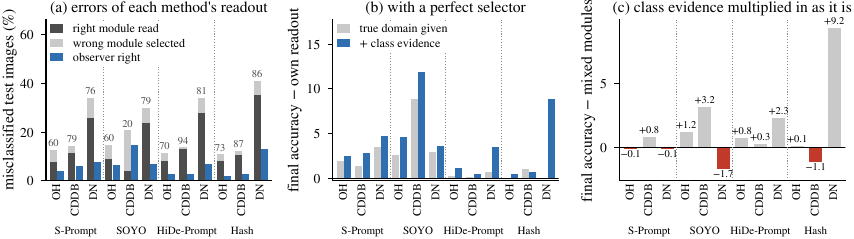}
    \caption{\textbf{What select-then-read loses} (test, 5 seeds, last stage, equal domain weights). (a)~Baseline errors by routing outcome, alongside those correctly classified by the observer alone. Top labels: percentage of errors despite correct routing. (b)~Final accuracy gains from providing the true domain, then multiplying in observer class evidence (as in \methodlight). (c)~Final accuracy change from multiplying evidence, at weight one, into the module mixture weighted by the observer's domain posterior.}
    \label{fig:empirical}
\end{figure*}
The evaluated prompt-based DIL implementations combine a query encoder, domain-conditioned prompt modules and a selector. We add an observer on the same QE features.
(i) The query encoder (QE) runs the frozen backbone without prompts, producing $\bz=f(\bx)\in\R^{r}$ for image $\bx$.
A prompt-free pass is one QE forward pass.
(ii) A module consists of a domain-conditioned prompt configuration (route) and its classification head. Reading it requires one prompted backbone pass.
Both passes use the same frozen backbone weights; each baseline learns its prompts and heads.
At stage $t$, $d\in\{1,\dots,t\}$ indexes modules and $y\in\Y$ denotes a class.
The native class scores are $b_d(y\mid\bx)$. For \sprompt and \soyo, these are also the posteriors $p_d$ used by \method.
\hide and Hash re-align a shared head over (domain, class) pairs. For a fixed route $d$, $b_d$ takes the maximum pair score per class, whereas $p_d$ applies softmax over all learned pairs and sums probabilities over the head's domain index (\suppsec{sec:supp-protocol}, ``Module posterior conversion'').
At stage $t$, \method fixes the baseline checkpoint and aligned head; we omit $t$ from $b_d$ and $p_d$.
(iii) The selector $s_t$ selects a domain module from $\bz$ using training-image statistics (\cref{tab:what-is-kept}).
Select-then-read thus uses one QE pass and one prompted pass: two encoder passes per image. Its prediction is
\begin{equation}
\hat{d}=s_t(\bz),\qquad
\hat{y}=\argmax_{y\in\Y}\;b_{\hat{d}}(y\mid\bx).
\label{eq:select-then-read}
\end{equation}
In \cref{eq:select-then-read}, the prompt-free feature affects the class decision only through the index $\hat{d}$, even when the selector scores every (domain, class) pair.
(iv) The observer (\cref{sec:observer}) is our separate linear classifier over (domain, class) pairs on the same $\bz$, requiring no extra encoder pass.

\begin{table}[t]
\centering
\caption{\textbf{Information computed from the prompt-free feature $\bz$ and used in each method's final prediction.}}
\label{tab:what-is-kept}
\footnotesize
\setlength{\tabcolsep}{2.2pt}
\resizebox{\linewidth}{!}{%
\begin{tabular}{@{}llll@{}}
\toprule
Method & Built from $\bz$ & Outputs & Prediction uses \\
\midrule
\sprompt~\cite{wang2022sprompt} & $k$-means centres & domain & module $\hat d$ \\
\soyo~\cite{wang2025soyo} & mixtures, linear head & domain & module $\hat d$ \\
\hide~\cite{wang2023hide} & class Gaussians, classifier & (domain, class) & module $\hat d$ \\
Hash~\cite{li2026hash} & class Gaussians, classifier & (domain, class) & module $\hat d$ \\
\midrule
\method & class Gaussians, linear layer & (domain, class) & all modules $\times$ evidence \\
\methodlight & the same observer & (domain, class) & one module $\times$ evidence \\
\bottomrule
\end{tabular}}
\end{table}

\subsection{The readout problem}
\label{sec:readout-problem}
Two properties of DIL make the readout a distinct problem.
First, routing and classification are separate: the correct domain's module may misclassify images that the observer classifies correctly. Shared labels allow their class posteriors to be combined.
Second, a rehearsal-free learner can fit a rule combining modules and evidence only on newest-domain images, yet must use it across all learned domains.
We therefore hold the modules fixed and ask:

\smallskip
\noindent Given a frozen backbone, fixed module posteriors $p_1,\dots,p_t$, prompt-free class statistics and only domain-$t$ images, how can we predict a test image's class in $\Y$ without updating modules or retaining images?
\smallskip

\subsection{Empirical study: what select-then-read loses}
\label{sec:loss}

We examine the four methods in \cref{tab:what-is-kept} on \oh, \cddb and \dn (OH, CDDB, DN; \cref{sec:setup}). In these twelve primary settings, we use the observer of \cref{sec:method} as a probe.

\paragraph{Errors by routing outcome.}
Errors under \cref{eq:select-then-read} fall into two groups: those following incorrect routing and those occurring despite correct routing.
The latter account for 60--94\% of all errors in eleven of the twelve settings (\cref{fig:empirical}a). Routing errors dominate only for \soyo on \cddb, where the selector identifies the true domain for 62\% of images.
The observer alone correctly classifies 20--71\% of all images misclassified by these methods (blue).

\paragraph{With the true domain given.}
Providing the true domain of every test image improves final accuracy by $1.4$--$8.9$ points for \sprompt and \soyo, but by at most $1.1$ for \hide and Hash (\cref{fig:empirical}b), whose selectors already identify the true domain for 82--92\% of images (\supptab{tab:supp-diag}).
Multiplying the observer's class evidence into the true domain's module prediction adds $0.3$--$8.8$ points in eleven of the twelve settings ($-0.4$ for Hash on \cddb).

\paragraph{Evidence at weight one.}
We next mix modules using the observer's domain posterior and multiply in its class evidence at weight one, \ie take the plain product of the two class posteriors. Final accuracy decreases in four settings, most for \soyo on \dn ($-1.7$ points), but improves by up to $+9.2$ points elsewhere (\cref{fig:empirical}c).
The appropriate weight varies across benchmarks and methods, and must be estimated using only the newest domain.

\section{Method}
\label{sec:method}
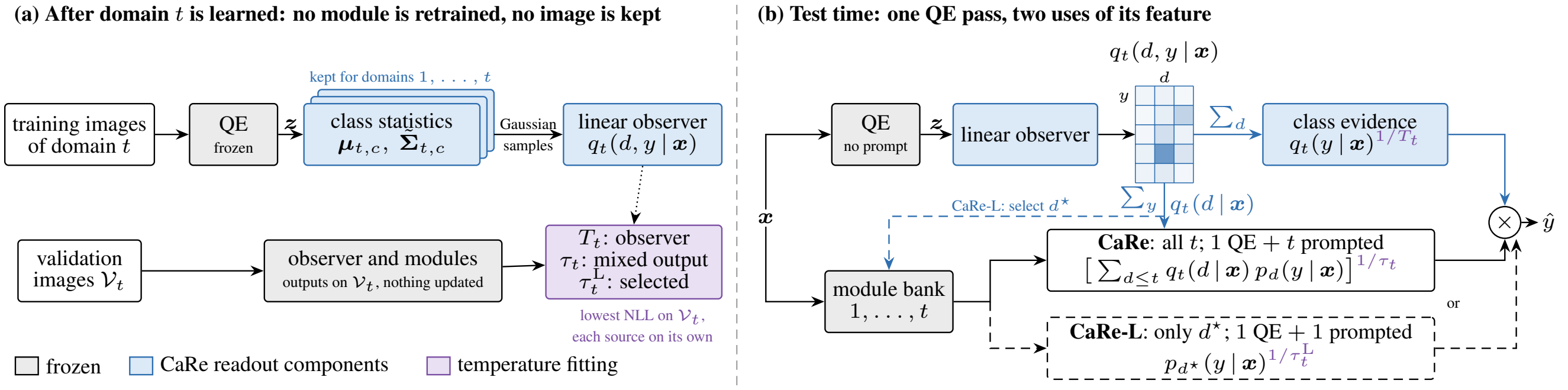
\begin{figure*}[t]
    \centering
    \resizebox{\textwidth}{!}{\begin{tikzpicture}[x=1cm,y=1cm,font=\scriptsize,>={Stealth[length=1.5mm,width=1.2mm]},line width=.45pt,
    box/.style={draw,rounded corners=1.2pt,minimum height=7mm,inner xsep=2.5pt,inner ysep=1.5pt,align=center},
    frz/.style={box,fill=black!8},
    new/.style={box,fill=carefill,draw=careline},
    scl/.style={box,fill=scalefill,draw=scaleline},
    lbl/.style={inner sep=1.5pt},
    title/.style={font=\scriptsize\bfseries,anchor=west,inner sep=0pt}]
  \node[title] at (0,4.4) {(a) After domain $t$ is learned: no module is retrained, no image is kept};
  \node[box,minimum width=14mm] (imgs) at (0.75,3.05) {training images\\[-1pt]of domain $t$};
  \node[frz,minimum width=10mm] (vit) at (2.5,3.05) {QE\\[-1pt]{\tiny frozen}};
  \draw[fill=carefill,draw=careline,rounded corners=1.2pt] (3.46,2.86) rectangle (5.46,3.56);
  \draw[fill=carefill,draw=careline,rounded corners=1.2pt] (3.38,2.78) rectangle (5.38,3.48);
  \node[new,minimum width=20mm] (stat) at (4.3,3.05) {class statistics\\[-1pt]$\bmu_{t,c},\ \tilde{\bSigma}_{t,c}$};
  \node[font=\tiny,text=careline,anchor=south,inner sep=1pt] at (4.4,3.57) {kept for domains $1,\dots,t$};
  \node[new,minimum width=18mm] (obs) at (7.15,3.05) {linear observer\\[-1pt]$q_t(d,y\,|\,\bx)$};
  \draw[->] (imgs) -- (vit);
  \draw[->] (vit) -- node[above,lbl] {$\bz$} (stat);
  \draw[->] (5.46,3.05) -- node[above,lbl,font=\tiny] {Gaussian} node[below,lbl,font=\tiny] {samples} (obs);
  \node[box,minimum width=14mm] (val) at (0.75,1.5) {validation\\[-1pt]images $\mathcal{V}_t$};
  \node[frz,minimum width=27mm] (both) at (4.2,1.5) {observer and modules\\[-1pt]{\tiny outputs on $\mathcal{V}_t$, nothing updated}};
  \node[scl,minimum width=20mm,inner xsep=2pt] (temp) at (7.05,1.6) {$T_t$: observer\\[-1pt]$\tau_t$: mixed output\\[-1pt]$\tau^{\rm L}_t$: selected};
  \node[font=\tiny,text=scaleline,anchor=north,inner sep=1pt] at (7.15,1.1) {lowest NLL on $\mathcal{V}_t$,};
  \node[font=\tiny,text=scaleline,anchor=north,inner sep=1pt] at (7.15,0.86) {each source on its own};
  \draw[->] (val) -- (both);
  \draw[->] (both) -- (temp);
  \draw[->,densely dotted] (obs.south) -- (temp.north);
  \draw[fill=black!8] (0.02,0.32) rectangle +(0.26,0.2);
  \node[anchor=west,inner sep=0pt] at (0.36,0.42) {frozen};
  \draw[fill=carefill,draw=careline] (1.32,0.32) rectangle +(0.26,0.2);
  \node[anchor=west,inner sep=0pt] at (1.66,0.42) {\method readout components};
  \draw[fill=scalefill,draw=scaleline] (4.7,0.32) rectangle +(0.26,0.2);
  \node[anchor=west,inner sep=0pt] at (5.04,0.42) {temperature fitting};
  \draw[black!35,densely dashed] (8.22,0.2) -- (8.22,4.55);
  \node[title] at (8.45,4.4) {(b) Test time: one QE pass, two uses of its feature};
  \node[inner sep=1pt] (x) at (8.55,2.1) {$\bx$};
  \node[frz,minimum width=10mm] (vit2) at (9.8,3.05) {QE\\[-1pt]{\tiny no prompt}};
  \node[new,minimum width=13mm] (obs2) at (11.5,3.05) {linear observer};
  \draw[->] (x) |- (vit2);
  \draw[->] (vit2) -- node[above,lbl] {$\bz$} (obs2);
  \foreach \c/\r/\v in {0/0/8,1/0/14,2/0/6, 0/1/10,1/1/70,2/1/18, 0/2/6,1/2/22,2/2/9, 0/3/5,1/3/12,2/3/30, 0/4/7,1/4/9,2/4/5}
      \fill[careline!\v] (12.75+0.22*\c,2.5+0.22*\r) rectangle +(0.22,0.22);
  \draw[careline,line width=.3pt,step=0.22cm,shift={(12.75,2.5)}] (0,0) grid (0.66,1.1);
  \coordinate (gw) at (12.75,3.05);
  \coordinate (ge) at (13.41,3.05);
  \coordinate (gs) at (13.08,2.5);
  \node[font=\tiny,anchor=south,inner sep=1pt] at (13.08,3.6) {$d$};
  \node[font=\tiny,anchor=east,inner sep=1pt] at (12.73,3.47) {$y$};
  \node[anchor=south,inner sep=1pt] at (13.08,3.82) {$q_t(d,y\,|\,\bx)$};
  \draw[->] (obs2) -- (gw);
  \node[new,minimum width=21mm] (ev) at (15.25,3.05) {class evidence\\[-1pt]$q_t(y\,|\,\bx)^{\textcolor{scaleline}{1/T_t}}$};
  \draw[->,careline] (ge) -- node[above,lbl] {$\sum_{d}$} (ev);
  \node[frz,minimum width=13mm] (mods) at (9.95,1.15) {module bank\\[-1pt]$1,\dots,t$};
  \node[box,minimum width=44mm] (mix) at (13.95,1.62) {\textbf{\method}: all $t$; $1$ QE $+$ $t$ prompted\\[-1pt]$\big[\sum_{d\le t} q_t(d\,|\,\bx)\,p_d(y\,|\,\bx)\big]^{\textcolor{scaleline}{1/\tau_t}}$};
  \node[box,minimum width=44mm,densely dashed] (one) at (13.95,0.62) {\textbf{\methodlight}: only $d^\star$; $1$ QE $+$ $1$ prompted\\[-1pt]$p_{d^\star}(y\,|\,\bx)^{\textcolor{scaleline}{1/\tau^{\rm L}_t}}$};
  \draw[->] (x) |- (mods);
  \draw[->] (mods.east) -- (11.1,1.15) |- (mix.west);
  \draw[->,densely dashed] (11.1,1.15) |- (one.west);
  \coordinate (route) at (13.08,2.12);
  \draw[careline] (gs) -- node[left,lbl] {$\sum_{y}$} node[right,lbl,pos=.65] {$q_t(d\,|\,\bx)$} (route);
  \draw[->,careline] (route) -- (gs |- mix.north);
  \draw[->,careline,densely dashed] (route) -- (10.65,2.12) -| (mods.north);
  \node[above,lbl,font=\tiny,text=careline] at (11.35,2.12) {\methodlight: select $d^\star$};
  \node[circle,draw,inner sep=0pt,minimum size=3.6mm] (prod) at (16.95,2.05) {$\times$};
  \node[inner sep=1pt] (yhat) at (17.45,2.05) {$\hat y$};
  \draw[->,careline] (ev.east) -| (prod.north);
  \draw[->] (mix.east) -| (prod.south);
  \draw[->,densely dashed] (one.east) -| ([xshift=1.3mm]prod.south);
  \node[anchor=west,font=\tiny,inner sep=1pt] at (16.25,1.12) {or};
  \draw[->] (prod) -- (yhat);
\end{tikzpicture}}
    \caption{\textbf{\method and \methodlight.} (a)~Stored class statistics yield Gaussian features for observer training. $T_t$ (class evidence), $\tau_t$ (mixture) and $\tau_t^{\rm L}$ (selected module) minimise negative log-likelihood (NLL) on newest-domain validation images. (b)~One frozen, prompt-free QE pass feeds the shared observer. Summing its joint posterior over classes gives domain weights; over domains, class evidence. Solid: \method mixes all $t$ modules, then applies $\tau_t$. Dashed: \methodlight runs the observer-selected $d^\star$ with $\tau_t^{\rm L}$. Both share the tempered class evidence. Blue denotes readout components.}
    \label{fig:method}
\end{figure*}

\method and \methodlight share the QE features, class statistics and observer (\cref{fig:method}).
The observer scores (domain, class) pairs for all four methods, including those with domain-only selectors.
\Cref{alg:readouts} lists what each stage stores, trains and fits, and how both readouts combine module predictions with the shared evidence.

\subsection{Shared observer from feature statistics}
\label{sec:observer}
At stage $t$, frozen QE features of domain $t$ give a mean $\bmu_{t,c}\in\R^r$ and sample covariance $\bSigma_{t,c}\in\R^{r\times r}$ for each class $c\in\Y$ with $n_{t,c}$ training images.
The covariance has rank at most $\min(r,n_{t,c}-1)$, so it is singular when $n_{t,c}\le r$ ($r=768$ here)~\cite{friedman1989rda}.
We shrink it towards the pooled within-domain covariance $\bar{\bSigma}_t$ (\suppeq{eq:supp-pooled-covariance}):
\begin{equation}
\tilde{\bSigma}_{t,c}=(1-g)\,\bSigma_{t,c}+g\,\bar{\bSigma}_t,\qquad g=\frac{r}{n_{t,c}+r}.
\label{eq:shrink}
\end{equation}
This fixed dimension-based heuristic gives the class and pooled estimates equal weight at $n_{t,c}=r$ and reduces pooling as the class sample size grows.
The observer is a linear layer on $\bz$ with one softmax over available (domain, class) pairs.
At each stage, it minimises cross-entropy on joint labels using samples from $\mathcal{N}(\bmu_{d,c},\tilde{\bSigma}_{d,c})$: $640$ per pair per epoch for $30$ epochs. Parameters carry over between stages.
Pairs without training images are masked during training and inference. Sampling needs no earlier-domain images (\suppsec{sec:supp-protocol}).
The joint output $q_t(d,y\mid\bx)$ yields two marginals:
\begin{equation}
q_t(d\mid\bx)=\textstyle\sum_{y}q_t(d,y\mid\bx),\quad
q_t(y\mid\bx)=\textstyle\sum_{d\le t}q_t(d,y\mid\bx),
\end{equation}
with class sums over $\Y$ and domain sums over $\{1,\dots,t\}$.

\subsection{Temperatures for both readouts}
\label{sec:calibration}
The observer learns from Gaussian features and the modules from images; their over-confidence can differ (\cref{sec:exp-calibration}). Separate temperatures adjust both confidence scales, whereas a weight-only fit leaves the module scale fixed.
At stage $t$, the only available labelled images excluded from training are $\mathcal{V}_t$.
For a class posterior $h$ and a temperature $u>0$, let
\begin{equation}
\mathcal{L}_t(h,u)=-\frac{1}{|\mathcal{V}_t|}\sum_{(\bx,y)\in\mathcal{V}_t}\log\frac{h(y\mid\bx)^{1/u}}{\sum_{y'}h(y'\mid\bx)^{1/u}}
\label{eq:val-loss}
\end{equation}
denote its negative log-likelihood (NLL) on $\mathcal{V}_t$.
\method uses the module mixture $m_t(y\mid\bx)=\sum_{d\le t}q_t(d\mid\bx)\,p_d(y\mid\bx)$; \methodlight uses $p_{d^\star}$, where $d^\star=\argmax_d q_t(d\mid\bx)$.
We fit
\begin{equation}
T_t=\argmin_{T}\;\mathcal{L}_t(q_t(y\mid\cdot),T),\qquad
\tau_t=\argmin_{\tau}\;\mathcal{L}_t(m_t,\tau),
\label{eq:temperature}
\end{equation}
and fit $\tau_t^{\text{L}}$ separately to $p_{d^\star}$ by the same NLL.
All fits use fixed logarithmic grids shared across methods, benchmarks and stages (\suppsec{sec:supp-protocol}).
$T_t$ acts only on the class marginal after domain summation; the untempered domain posterior sets module weights or selection.
$\tau_t$ acts after mixing. All model parameters stay fixed; we discard $\mathcal{V}_t$ after stage $t$.

\begin{algorithm}[H]
\caption{\method and \methodlight at stage $t$}
\label{alg:readouts}
\small
\algnotext{EndIf}
\begin{algorithmic}[1]
\Statex \textbf{After the baseline's stage-$t$ training on $\D_t$:}
\State Store $\bmu_{t,c}$, $\tilde{\bSigma}_{t,c}$ from QE features of $\D_t$\Comment{\cref{eq:shrink}}
\State Train $q_t$ on samples of $\mathcal{N}(\bmu_{d,c},\tilde{\bSigma}_{d,c})$, $d\le t$
\State Fit $T_t$, $\tau_t$, $\tau_t^{\rm L}$ on $\mathcal{V}_t$; discard $\mathcal{V}_t$\Comment{\cref{eq:temperature}}
\Statex \textbf{Inference on a test image $\bx$:}
\State $\bz\gets f(\bx)$; evaluate $q_t(d,y\mid\bx)$ from $\bz$\Comment{one QE pass}
\State $\pi_d\gets\sum_y q_t(d,y\mid\bx)$\Comment{domain weights}
\State $e_y\gets\sum_{d\le t} q_t(d,y\mid\bx)$\Comment{class evidence}
\If{\method}\Comment{$t$ prompted passes}
  \State Run $p_d$ for every $d\le t$
  \State $h_y\gets\sum_{d\le t}\pi_d\,p_d(y\mid\bx)$; $u\gets\tau_t$
\Else\Comment{\methodlight: one prompted pass}
  \State $d^\star\gets\argmax_d\pi_d$; run only $p_{d^\star}$
  \State $h_y\gets p_{d^\star}(y\mid\bx)$; $u\gets\tau_t^{\rm L}$
\EndIf
\State \Return $\argmax_y\bigl[\tfrac{1}{u}\log h_y+\tfrac{1}{T_t}\log e_y\bigr]$\Comment{\cref{eq:readout,eq:light}}
\end{algorithmic}
\end{algorithm}

\subsection{Full and single-module readouts}
\label{sec:readout}
\paragraph{\method: all modules.}
The full class score is
\begin{equation}
S_t(y\mid\bx)=\frac{1}{\tau_t}\log\sum_{d\le t}q_t(d\mid\bx)\,p_d(y\mid\bx)\;+\;\frac{1}{T_t}\log q_t(y\mid\bx),
\label{eq:readout}
\end{equation}
and the prediction is $\argmax_y S_t(y\mid\bx)$.
The first term combines domain inference and within-domain prediction~\cite{wang2023hide} through module mixing; the second adds class evidence.
This product of experts~\cite{hinton2002poe} multiplies the two tempered posteriors.
With source posteriors fixed, prediction depends on the temperatures only through the evidence weight $w_t=\tau_t/T_t$, the relative weight of class evidence.
\Cref{sec:exp-calibration} compares this weight with one fitted directly on $\mathcal{V}_t$, alone or jointly with an overall temperature.
In \cref{fig:teaser}, the mixture favours ``bottle'' ($0.6$ against $0.4$) and the observer ``cup'' ($0.8$ against $0.2$); their product predicts ``cup'' whenever $w_t>0.293$.

\Cref{eq:readout} requires one QE pass and $t$ prompted passes, totalling $t+1$ encoder passes per image.

\paragraph{\methodlight: one selected module.}
\methodlight replaces the mixture with the selected module:
\begin{equation}
S_t^{\text{L}}(y\mid\bx)=\frac{1}{\tau_t^{\text{L}}}\log p_{d^\star}(y\mid\bx)+\frac{1}{T_t}\log q_t(y\mid\bx).
\label{eq:light}
\end{equation}
It retains the baseline's two encoder passes.

\begin{table*}[t]
\centering
\caption{\textbf{Overall performance} (test; mean $\pm$ std over 5 module seeds). Each block compares the method's own readout with \method and \methodlight on the same checkpoints. Shaded: our readouts. Bottom: the observer alone, shared across methods and runs within each benchmark (no seed std). Bold: best per column.}
\label{tab:main}
\footnotesize
\setlength{\tabcolsep}{7pt}
\begin{tabular}{@{}ll cc cc cc@{}}
\toprule
 & & \multicolumn{2}{c}{\oh} & \multicolumn{2}{c}{\cddb} & \multicolumn{2}{c}{\dn} \\
\cmidrule(lr){3-4}\cmidrule(lr){5-6}\cmidrule(l){7-8}
Method & Readout & AvgACC & Final & AvgACC & Final & AvgACC & Final \\
\midrule
\sprompt~\cite{wang2022sprompt} & Own & 84.76{\scriptsize$\,\pm$\,0.41} & 87.29{\scriptsize$\,\pm$\,0.49} & 90.23{\scriptsize$\,\pm$\,0.81} & 85.60{\scriptsize$\,\pm$\,1.92} & 65.51{\scriptsize$\,\pm$\,0.10} & 65.81{\scriptsize$\,\pm$\,0.03} \\
\rowcolor{carefill!55} & \method & 86.80{\scriptsize$\,\pm$\,0.27} & 89.37{\scriptsize$\,\pm$\,0.17} & 91.87{\scriptsize$\,\pm$\,0.43} & 88.34{\scriptsize$\,\pm$\,0.75} & 68.64{\scriptsize$\,\pm$\,0.04} & 69.29{\scriptsize$\,\pm$\,0.05} \\
\rowcolor{carefill!55} & \methodlight & 86.71{\scriptsize$\,\pm$\,0.28} & 89.14{\scriptsize$\,\pm$\,0.21} & 91.77{\scriptsize$\,\pm$\,0.29} & 88.09{\scriptsize$\,\pm$\,0.52} & 68.57{\scriptsize$\,\pm$\,0.03} & 69.18{\scriptsize$\,\pm$\,0.05} \\
\midrule
\soyo~\cite{wang2025soyo} & Own & 82.95{\scriptsize$\,\pm$\,0.88} & 85.25{\scriptsize$\,\pm$\,0.58} & 89.96{\scriptsize$\,\pm$\,0.49} & 79.24{\scriptsize$\,\pm$\,0.95} & 69.33{\scriptsize$\,\pm$\,0.08} & 69.91{\scriptsize$\,\pm$\,0.08} \\
\rowcolor{carefill!55} & \method & 87.22{\scriptsize$\,\pm$\,0.49} & 89.41{\scriptsize$\,\pm$\,0.12} & \textbf{95.68}{\scriptsize$\,\pm$\,0.31} & \textbf{90.01}{\scriptsize$\,\pm$\,0.85} & \textbf{71.55}{\scriptsize$\,\pm$\,0.05} & \textbf{72.15}{\scriptsize$\,\pm$\,0.08} \\
\rowcolor{carefill!55} & \methodlight & 87.09{\scriptsize$\,\pm$\,0.46} & 89.20{\scriptsize$\,\pm$\,0.22} & 95.62{\scriptsize$\,\pm$\,0.30} & 89.77{\scriptsize$\,\pm$\,0.79} & 71.44{\scriptsize$\,\pm$\,0.05} & 71.97{\scriptsize$\,\pm$\,0.09} \\
\midrule
\hide~\cite{wang2023hide} & Own & 86.05{\scriptsize$\,\pm$\,0.32} & 88.51{\scriptsize$\,\pm$\,0.29} & 91.09{\scriptsize$\,\pm$\,0.31} & 86.15{\scriptsize$\,\pm$\,0.55} & 65.06{\scriptsize$\,\pm$\,0.08} & 65.99{\scriptsize$\,\pm$\,0.06} \\
\rowcolor{carefill!55} & \method & 86.98{\scriptsize$\,\pm$\,0.32} & 89.43{\scriptsize$\,\pm$\,0.25} & 90.90{\scriptsize$\,\pm$\,0.25} & 86.57{\scriptsize$\,\pm$\,0.44} & 67.68{\scriptsize$\,\pm$\,0.06} & 68.46{\scriptsize$\,\pm$\,0.07} \\
\rowcolor{carefill!55} & \methodlight & 86.94{\scriptsize$\,\pm$\,0.33} & 89.33{\scriptsize$\,\pm$\,0.25} & 90.91{\scriptsize$\,\pm$\,0.25} & 86.58{\scriptsize$\,\pm$\,0.45} & 67.63{\scriptsize$\,\pm$\,0.06} & 68.37{\scriptsize$\,\pm$\,0.05} \\
\midrule
Hash~\cite{li2026hash} & Own & 86.40{\scriptsize$\,\pm$\,0.24} & 89.07{\scriptsize$\,\pm$\,0.07} & 92.37{\scriptsize$\,\pm$\,0.36} & 87.75{\scriptsize$\,\pm$\,0.88} & 62.42{\scriptsize$\,\pm$\,0.61} & 58.89{\scriptsize$\,\pm$\,0.70} \\
\rowcolor{carefill!55} & \method & \textbf{87.24}{\scriptsize$\,\pm$\,0.21} & 89.46{\scriptsize$\,\pm$\,0.19} & 92.03{\scriptsize$\,\pm$\,0.35} & 88.24{\scriptsize$\,\pm$\,0.78} & 67.73{\scriptsize$\,\pm$\,0.13} & 67.61{\scriptsize$\,\pm$\,0.13} \\
\rowcolor{carefill!55} & \methodlight & 87.23{\scriptsize$\,\pm$\,0.21} & \textbf{89.48}{\scriptsize$\,\pm$\,0.18} & 92.06{\scriptsize$\,\pm$\,0.34} & 88.22{\scriptsize$\,\pm$\,0.83} & 67.71{\scriptsize$\,\pm$\,0.12} & 67.61{\scriptsize$\,\pm$\,0.12} \\
\midrule
\multicolumn{2}{@{}l}{\textcolor{black!60}{Observer alone (prompt-free)}} & \textcolor{black!60}{85.72} & \textcolor{black!60}{87.28} & \textcolor{black!60}{89.26} & \textcolor{black!60}{86.37} & \textcolor{black!60}{66.05} & \textcolor{black!60}{66.69} \\
\bottomrule
\end{tabular}

\end{table*}

\section{Experiments}
\label{sec:experiments}

\begin{table*}[t]
\centering
\caption{\textbf{Readout controls} (test AvgACC, 5-seed means). (A), (C), (D): changes from own readout in percentage points (pp); (B) and the first row: accuracy (\%). Mean: twelve settings; ---: no class scores (domain-only selectors) or no mean. $B$: selected route, summed over head domains per class. Final accuracy: Supp. Tables~\suppref{tab:supp-ablation-final} and~\suppref{tab:supp-reuse}.}
\label{tab:ablation}
\scriptsize
\setlength{\tabcolsep}{3.9pt}
\begin{tabular}{@{}l ccc ccc ccc ccc c@{}}
\toprule
 & \multicolumn{3}{c}{\sprompt} & \multicolumn{3}{c}{\soyo} & \multicolumn{3}{c}{\hide} & \multicolumn{3}{c}{Hash} & \\
\cmidrule(lr){2-4}\cmidrule(lr){5-7}\cmidrule(lr){8-10}\cmidrule(lr){11-13}
Readout & OH & CDDB & DN & OH & CDDB & DN & OH & CDDB & DN & OH & CDDB & DN & mean \\
\midrule
Own readout (AvgACC) & 84.76 & 90.23 & 65.51 & 82.95 & 89.96 & 69.33 & 86.05 & 91.09 & 65.06 & 86.40 & 92.37 & 62.42 & \\
\midrule
\rowcolor{black!6}\multicolumn{14}{@{}l}{\textbf{(A) Routing and class evidence}\quad $\Delta$AvgACC (pp)} \\
\quad routing only: one module & +0.89 & +1.26 & +1.55 & +1.13 & +4.07 & +0.79 & +0.01 & +0.03 & $-$0.01 & +0.08 & +0.21 & +0.03 & +0.84 \\
\quad routing only: all modules & +1.02 & +1.48 & +1.65 & +1.39 & +4.24 & +0.89 & +0.05 & +0.02 & +0.03 & +0.08 & +0.19 & +0.05 & +0.92 \\
\quad observer evidence: own route, separate temperatures & +2.03 & +1.04 & +2.90 & +4.15 & +1.47 & +2.17 & +0.96 & $-$0.18 & +2.75 & +0.81 & $-$0.40 & +5.35 & +1.92 \\
\quad observer alone & +0.96 & $-$0.97 & +0.54 & +2.77 & $-$0.70 & $-$3.28 & $-$0.33 & $-$1.83 & +1.00 & $-$0.67 & $-$3.12 & +3.64 & $-$0.17 \\
\rowcolor{carefill!55}\quad both: all modules (\method) & +2.04 & +1.64 & +3.13 & +4.28 & +5.72 & +2.22 & +0.93 & $-$0.19 & +2.62 & +0.84 & $-$0.34 & +5.31 & +2.35 \\
\rowcolor{carefill!55}\quad both: one module (\methodlight) & +1.95 & +1.54 & +3.06 & +4.14 & +5.66 & +2.11 & +0.89 & $-$0.18 & +2.57 & +0.84 & $-$0.32 & +5.29 & +2.30 \\
\midrule
\rowcolor{black!6}\multicolumn{14}{@{}l}{\textbf{(B) Existing selector scores}\quad AvgACC (\%)} \\
\quad $B$ $\times$ own selector class scores, weight one & --- & --- & --- & --- & --- & --- & 86.61 & 93.08 & 67.38 & 86.92 & 93.84 & 67.68 & --- \\
\quad \method with the selector as observer & --- & --- & --- & --- & --- & --- & 86.66 & 93.08 & 67.53 & 86.91 & 94.10 & 67.72 & --- \\
\midrule
\rowcolor{black!6}\multicolumn{14}{@{}l}{\textbf{(C) Other readouts}\quad $\Delta$AvgACC (pp)} \\
\quad two runs averaged (2$\times$ modules) & +1.51 & +0.98 & +0.99 & +2.32 & +0.22 & +1.53 & +0.65 & +0.21 & +0.85 & +0.56 & +0.57 & +1.16 & +0.96 \\
\quad mixture rule of BPG~\cite{wang2026bpg} & +0.19 & $-$0.41 & +0.15 & $-$0.03 & +2.58 & $-$0.50 & +0.04 & 0.00 & $-$1.10 & +0.09 & $-$0.05 & $-$0.13 & +0.07 \\
\midrule
\rowcolor{black!6}\multicolumn{14}{@{}l}{\textbf{(D) Evidence-weight fitting}\quad $\Delta$AvgACC (pp); observer-weighted module mixture} \\
\quad weight one & +1.82 & +1.51 & +2.11 & +4.28 & +5.69 & +0.25 & +0.95 & $-$0.14 & +2.56 & +0.78 & $-$0.46 & +5.45 & +2.07 \\
\quad a weight fitted alone & +1.53 & +1.78 & +1.66 & +3.64 & +5.16 & +0.89 & +0.32 & +0.08 & +0.03 & +0.34 & +0.16 & +0.05 & +1.30 \\
\quad a weight and a temperature fitted jointly & +2.14 & +1.67 & +3.27 & +4.34 & +4.88 & +2.62 & +0.95 & +0.03 & +2.53 & +0.90 & +0.10 & +4.42 & +2.32 \\
\bottomrule
\end{tabular}

\end{table*}

\subsection{Setup}
\label{sec:setup}
\paragraph{Benchmarks and methods.}
We evaluate \oh~\cite{venkateswara2017officehome} (OH; 65 classes; Art, Clipart, Product, Real World), \cddb~\cite{li2023cddb} (CDDB; real \vs fake; GauGAN, BigGAN, WildDeepfake, WhichFaceIsReal, SAN) and \dn~\cite{peng2019domainnet} (DN; 345 classes; clipart, infograph, painting, quickdraw, real, sketch).
Each domain has training, validation and test splits and arrives in the listed order.
We train \sprompt~\cite{wang2022sprompt}, \soyo~\cite{wang2025soyo}, \hide~\cite{wang2023hide} and Hash~\cite{li2026hash} with five seeds each in one codebase: 60 runs in total. All methods share the frozen ViT-B/16~\cite{dosovitskiy2021vit,steiner2022augreg}, data splits, domain order and per-stage training budget (\suppsec{sec:supp-protocol}).
\method reuses each stage's baseline checkpoints, with one observer per benchmark shared across runs.

\paragraph{Protocol.}
Temperatures and control weights are fitted on newest-domain validation images and fixed before test prediction. \method was developed on these benchmarks (\suppsec{sec:supp-implementation}); \cref{sec:exp-heldout} evaluates a held-out benchmark.
All readouts exclude test images duplicated in training or validation; \hide is evaluated per image to avoid batch-dependent predictions (\suppsec{sec:supp-protocol}).
We report mean $\pm$ std over five module seeds for AvgACC and final accuracy (\suppsec{sec:supp-metrics}), with AvgF in \supptabrange{tab:supp-full-OH}{tab:supp-full-DN}. Supplementary code provides \method, all redistributable baseline code and reproduction commands.

\subsection{Overall performance}
\label{sec:exp-main}

\paragraph{\method raises the final accuracy of every method.}
In all twelve settings, \method improves mean final accuracy over each method's own readout and the observer alone (\cref{tab:main}), averaging $3.2$ points over the former (median $2.4$) and $2.2$ over the latter. Final accuracy improves in 56 of the 60 runs, and AvgACC in 51 (\supptab{tab:supp-runs}).
For \sprompt and \soyo, both metrics improve in all 30 runs. The largest final accuracy gain, $10.8$ points for \soyo on \cddb, comes mainly from the last two domains, where its own readout is weakest.
\hide and Hash gain most on \dn, where Hash's final accuracy rises from $58.9$ to $67.6$. On \cddb, their final accuracy improves by $0.4$ and $0.5$ points, while AvgACC falls by $0.2$ and $0.3$ (\cref{sec:exp-ablation}).
\method reduces AvgF in nine of twelve settings (\supptabrange{tab:supp-full-OH}{tab:supp-full-DN}), most for Hash on \dn ($12.0$ to $3.4$), where its accuracy gain grows from $2.0$ points at the first stage to $8.7$ at the last (\suppfig{fig:stages}).
\methodlight stays within $0.14$ points of \method in AvgACC and $0.26$ in final accuracy throughout.

\subsection{Where the gain comes from}
\label{sec:exp-ablation}
\Cref{tab:ablation}(A--C) evaluates readout components, existing selector class scores and alternative module readouts.
\paragraph{Routing or evidence.}
\Cref{tab:ablation}(A) separates routing-only from own-route evidence.
Observer routing alone changes \hide and Hash by at most $0.21$ points; class evidence supplies their gains.
For \sprompt and \soyo, whose selectors are weaker, routing alone adds $+0.8$ to $+4.2$ points, and own-route evidence adds $+1.0$ to $+4.1$. Evidence contributes more on \oh and \dn, and routing on \cddb.
In AvgACC, \method outperforms both the module mixture and observer alone in ten of twelve settings.
At the first stage, with a single module and no routing, \method improves mean accuracy by $1.5$--$4.9$ points on \oh and \dn but lowers it by up to $0.9$ on \cddb (\suppfig{fig:stages}).
Final gains come mainly from misrouted images for \sprompt and \soyo, and from correctly routed images for \hide and Hash on \oh and \dn ($+8.0$ points for Hash on \dn; \suppfig{fig:supp-analysis}).

\paragraph{Reusing the selectors' class scores.}
Multiplying the selected route's posterior $B$ by selector class marginals at weight one (\cref{tab:ablation}(B), first row) needs no new observer or fitted scalar. Relative to $B$, five-seed mean AvgACC rises by $0.5$--$2.3$ points for \hide and $0.5$--$5.2$ for Hash, and all 30 runs improve.
$B$ matches each method's per-image readout within $0.1$ points (\supptab{tab:supp-reuse}).
For \hide and Hash, the evidence source is exchangeable: replacing the observer by the selector, with temperatures fitted as in \method (second row), improves AvgACC and final accuracy over the own readout in all six settings. It leads \method on \cddb by $2.2$ and $2.1$ AvgACC points and stays within $0.33$ on \oh and \dn; the observer serves all four methods, including domain-only selectors.

\paragraph{Other module readouts.}
Averaging two independent runs adds $0.2$--$2.3$ AvgACC points using two sets of trained modules (\cref{tab:ablation}(C)). \method gains more in ten of twelve settings for each metric (final accuracy in \supptab{tab:supp-ablation-final}).
The exceptions are \hide and Hash on \cddb for AvgACC, and Hash on \cddb and \oh for final accuracy.
BPG's rule~\cite{wang2026bpg} sparsely mixes module logits using feature-distance weights, without prompt-free class evidence. Its AvgACC stays within $0.41$ points of each method's own readout in nine settings. \method exceeds it in ten settings for AvgACC and all twelve for final accuracy.
For \method's two tempered posteriors (\supptab{tab:supp-controls}), the product performs at least as well as their average or maximum~\cite{gao2023lae}; entropy weighting~\cite{zhao2024safe} improves on it by at most $0.06$ points.

\begin{figure*}[t]
    \centering
    \includegraphics[width=\textwidth]{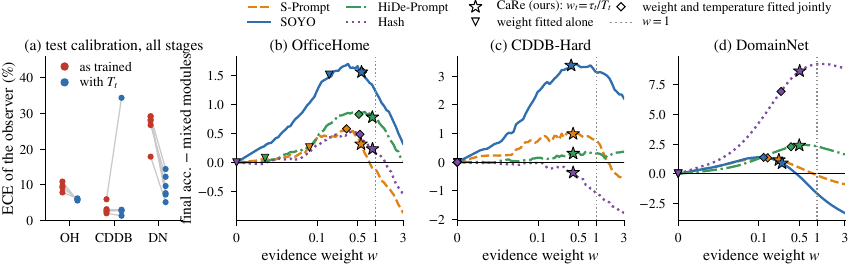}
    \caption{\textbf{Setting the evidence weight} (test, 5 seeds). (a)~Observer expected calibration error (ECE, lower is better; 15 bins, equal domain weights) across seen domains at each stage, before/after fitting $T_t$ on newest-domain validation images. The high blue CDDB point is the last stage (\cref{sec:exp-calibration}). (b--d)~Last-stage gain in final accuracy over the module mixture versus weight $w$; markers: validation fits. All $\triangledown$/$\diamond$ markers overlap at $w=0$ in (c).}
    \label{fig:calibration}
\end{figure*}

\subsection{Setting the evidence weight}
\label{sec:exp-calibration}

\paragraph{Calibration across domains.}
Although fitted on the newest domain, $T_t$ reduces observer ECE across all seen domains' test images from $18$--$29$ to $5$--$14$ on \dn and $8$--$11$ to $6$ on \oh (\cref{fig:calibration}a). After the last \dn stage, $\tau_t$ reduces module ECE from $24$ to $9.8$ for \hide and $29$ to $7.5$ for Hash.
At the last \cddb stage ($33$ validation images), temperatures reach or approach their grid limits (\supptab{tab:supp-scalars}). ECE rises from $6$ to $34$ for the observer and from $5$--$7$ to $31$--$34$ for the modules (\cref{fig:calibration}a; \supptab{tab:supp-diag}).

\paragraph{Last-stage weight selection.}
The diagnostic test-optimal weight varies by an order of magnitude across \oh and \dn settings: from $0.1$ for \sprompt and \soyo on \dn to $1.2$ for Hash on \dn. On \cddb it ranges from $0$ for Hash to $3$, the grid limit, for \hide (\cref{fig:calibration}b--d).
With its validation-fitted weight, \method achieves final accuracy within $0.22$ points of this optimum on average and $0.6$ at most (Hash on \dn). The mean gaps are $0.66$ for weight one, $0.63$ for the joint fit and $1.76$ for a weight fitted alone. The weight-only and joint fits select zero at the last \cddb stage (\cref{fig:calibration}c).

\paragraph{Accuracy across stages.}
\Cref{tab:ablation}(D) compares weight rules for the observer-weighted module mixture. Relative to weight one, separate temperatures add $1.0$ and $2.0$ points of AvgACC for \sprompt and \soyo on \dn, with changes within $0.25$ elsewhere.
By contrast, the weight-only fit minimises combined NLL on the newest domain and selects zero in 119 of the 120 \dn stage fits, discarding observer evidence. \method exceeds this control by $1.3$ to $5.3$ points of AvgACC on \dn, but falls $0.1$--$0.5$ below it for three methods on \cddb.
Excluding the last \cddb stage, zero weights occur where modules are over-confident on the newest domain: in $98\%$ of fits with $\tau_t\ge1.3$ but $3\%$ with $\tau_t<1.1$ (\suppfig{fig:supp-collapse}).
When both sources favour the same class, positive evidence weights increase its confidence; adjusting the weight alone cannot correct module over-confidence.
Jointly fitting the weight and a temperature nearly matches \method's mean AvgACC (\supptab{tab:supp-joint}; \suppsec{sec:supp-joint}).

\subsection{A held-out benchmark}
\label{sec:exp-heldout}
\core~\cite{lomonaco2017core50} contains 50 objects recorded in eleven sessions with different backgrounds and lighting.
\core was not used during development and tests the fixed readout on new recording conditions (\suppsec{sec:supp-core50}).
Its eight training sessions define the domains. After each stage, we assess transfer beyond them on the three standard unseen test sessions (s3, s7, s10).
\begin{table}[!htb]
\centering
\caption{\textbf{Unseen sessions on the held-out benchmark \core} (standard test sessions s3, s7, s10; 5-seed test means). AvgACC averages unseen-session accuracy over eight learning stages; Final is accuracy after the last stage.}
\label{tab:core50}
\footnotesize
\setlength{\tabcolsep}{5pt}
\begin{tabular}{@{}l cc cc@{}}
\toprule
 & \multicolumn{2}{c}{AvgACC} & \multicolumn{2}{c}{Final}\\
\cmidrule(lr){2-3}\cmidrule(l){4-5}
Method & own & + \method & own & + \method\\
\midrule
\textcolor{black!60}{Observer alone} & \multicolumn{2}{c}{\textcolor{black!60}{83.33}} & \multicolumn{2}{c}{\textcolor{black!60}{86.77}}\\
\midrule
\sprompt & 81.47 & 86.71 & 83.00 & 89.30\\
\soyo & 82.67 & 88.64 & 83.31 & 90.01\\
\hide & 86.65 & 87.52 & 88.32 & 90.34\\
Hash & 86.61 & 87.42 & 89.72 & 90.54\\
\bottomrule
\end{tabular}

\end{table}

\paragraph{Unseen sessions.}
\method improves final accuracy over both the methods' own readouts and the observer alone in all twenty runs (\cref{tab:core50}). As on \oh and \cddb, \sprompt and \soyo gain most; mixing modules accounts for at least half their final gain (\supptab{tab:supp-core50-unseen}).

On test images from the trained sessions (baselines $96.3$--$97.7\%$), \method changes five-seed mean AvgACC and final accuracy by $-0.39$ to $+0.33$ points (\supptab{tab:supp-core50-full}).

\subsection{Robustness and cost}
\label{sec:exp-cost}
Across five observer seeds with refitted temperatures, \method's AvgACC std is at most $0.23$ points. Each observer improves mean final accuracy in all twelve settings (\supptab{tab:supp-seeds}).
At the last stage, \methodlight takes $1.00$--$1.02\times$ the per-image inference time of the baseline; \method takes $2.4$--$3.5\times$ (\supptab{tab:supp-cost}). Observer training adds at most $2.5$ minutes per stage on one GPU.
\method stores a mean and covariance per learned (domain, class) pair: 586\,MiB on \oh, 23\,MiB on \cddb and 4.6\,GiB on \dn. \hide and Hash already store these statistics; \sprompt and \soyo incur additional storage. On \dn, keeping 16 eigen-directions per class covariance, shrunk towards the pooled one, needs 117\,MiB and changes \method's mean AvgACC by $-0.01$; one covariance per domain (20\,MiB) loses $1.03$ (\supptab{tab:supp-storage}).

\paragraph{Broader comparison.}
On \cddb and \dn (duplicate-free test splits), \soyo with \method exceeds SLCA~\cite{zhang2023slca}, the strongest other method, by $0.2$ and $2.8$ points of AvgACC, respectively, and a \ranpac-style head by \mbox{$6.8$--$7.5$} points; both comparators lead on \oh (\supptab{tab:supp-broad}). SLCA fine-tunes the backbone, whereas this head replaces the classifier.

\section{Conclusion}
\label{sec:conclusion}
\label{sec:limitations}
Select-then-read computes a QE feature per test image but uses it only for routing.
In eleven of twelve settings, most errors occur after correct routing, so better domain selection alone cannot fix them.

\method reuses this feature and the trained modules; no module is retrained.
A linear observer, trained from stored class statistics, not images, weights the modules and supplies class evidence, with temperatures fitted on newest-domain validation images; \methodlight keeps the two-encoder-pass budget.
\method improves mean final accuracy in all twelve primary settings, by $3.2$ points on average over each method's own readout, and on unseen sessions of the held-out \core benchmark in all twenty runs.

\paragraph{Limitations.}
Benefits depend on complementary class evidence.
At the last \cddb stage, the positive evidence weight depends on temperature-grid limits (\suppsec{sec:supp-scalars}).
Other module types and backbones beyond ViT-B/16 remain future work.

\section*{LLM Usage Statement}
\label{supp:ai_tools}

The authors developed the research hypotheses from their assessment of limitations in prior work. OpenAI tools (ChatGPT and Codex) and Anthropic tools (Claude and Claude Code) were used to write and refactor experiment code, with data-related use limited to code for data loading, preprocessing and dataset splitting; to translate and edit the text, prepare figures and other visual material, organize research materials and refine the authors' related-work draft; and to give suggestions and critical feedback on the hypotheses, methods, interpretation of results and the match between evidence and claims. Google Gemini was used to edit the text and to give suggestions and critical feedback on the manuscript.

The authors reviewed and, where needed, adapted all generated material and suggestions, and made all decisions on research direction, methods, experiments and interpretation. Having reviewed the code and the complete manuscript, they take full responsibility for the submitted content, its accuracy and its integrity.

{
    \small
    \bibliographystyle{ieeenat_fullname}
    \bibliography{main}
}

\clearpage
\makeatletter
\setlength{\@fptop}{0pt}\setlength{\@fpsep}{12pt plus 2pt}\setlength{\@fpbot}{0pt plus 1fil}
\setlength{\@dblfptop}{0pt}\setlength{\@dblfpsep}{12pt plus 2pt}\setlength{\@dblfpbot}{0pt plus 1fil}
\makeatother
\setcounter{dbltopnumber}{99}
\renewcommand{\dbltopfraction}{0.99}
\renewcommand{\textfraction}{0.01}
\renewcommand{\floatpagefraction}{0.85}
\renewcommand{\dblfloatpagefraction}{0.85}
\setlength{\dbltextfloatsep}{8pt plus 2pt minus 2pt}
\setlength{\textfloatsep}{8pt plus 2pt minus 2pt}
\setlength{\floatsep}{8pt plus 2pt minus 2pt}
\raggedbottom
\clearpage
\newcommand{\suppentry}[3]{%
  \par\noindent\hyperref[#1]{\makebox[1.35em][l]{\textbf{\ref*{#1}.}}\textcolor{black}{\textbf{#2}}}%
  \nobreak\leaders\hbox to .55em{\hss\textcolor{black!35}{.}\hss}\hfill\nobreak
  \hyperref[#1]{\textcolor{black!70}{\pageref*{#1}}}\par
  {\leftskip=1.35em\rightskip=1.2em plus 1fil\footnotesize\color{black!62}#3\par}\vspace{6pt}}
\twocolumn[{%
  \centering\Large\textbf{\thetitle}\\
  \vspace{0.5em}Supplementary Material\\
  \vspace{1.3em}
  \normalsize\small
  \begin{minipage}{\textwidth}\raggedright
    {\color{black!30}\hrule height .6pt}\vspace{5pt}
    \noindent{\normalsize\textbf{Contents}}\par\vspace{7pt}
    \begin{minipage}[t]{.475\textwidth}
      \suppentry{sec:supp-protocol}{Evaluation protocol}{Data and training (Tabs.~\ref*{tab:supp-splits}, \ref*{tab:supp-settings}), posterior conversion, validation fits and duplicates.}
      \suppentry{sec:supp-results}{Complete results}{AvgACC/Final/AvgF (Tabs.~\ref*{tab:supp-full-OH}--\ref*{tab:supp-full-DN}), runs (Tab.~\ref*{tab:supp-runs}), Final ablations (Tab.~\ref*{tab:supp-ablation-final}; cf. Tab.~\ref*{tab:ablation}), stage/routing gains (Figs.~\ref*{fig:stages}, \ref*{fig:supp-analysis}).}
      \suppentry{sec:supp-scalars}{Diagnostics and fitted scalars}{Scalars (Tab.~\ref*{tab:supp-scalars}), diagnostics (Tab.~\ref*{tab:supp-diag}), weight collapse (Fig.~\ref*{fig:supp-collapse}).}
      \suppentry{sec:supp-reuse}{The selectors' own class scores}{\hide/Hash evidence (Tab.~\ref*{tab:supp-reuse}) and validation (Tab.~\ref*{tab:supp-valcheck}).}
      \suppentry{sec:supp-cost}{Cost}{Inference (Tab.~\ref*{tab:supp-cost}), observer training, statistics storage and cheaper statistics (Tab.~\ref*{tab:supp-storage}).}
      \suppentry{sec:supp-seeds}{The observer's seed}{Five seeds and matched observers (Tab.~\ref*{tab:supp-seeds}).}
    \end{minipage}\hfill
    \begin{minipage}[t]{.475\textwidth}
      \suppentry{sec:supp-joint}{Fitting the weight with a temperature}{Joint versus weight-only fits and \method (Tab.~\ref*{tab:supp-joint}).}
      \suppentry{sec:supp-controls}{Two runs and other combination rules}{Two-run ensembles; average, maximum and entropy rules (Tab.~\ref*{tab:supp-controls}).}
      \suppentry{sec:supp-broad}{Other methods in the same codebase}{SLCA and a \ranpac-style head (Tab.~\ref*{tab:supp-broad}).}
      \suppentry{sec:supp-core50}{The held-out benchmark \core}{\core readouts (Tab.~\ref*{tab:supp-core50-full}), seeds (Tab.~\ref*{tab:supp-core50-seeds}), unseen sessions (Tab.~\ref*{tab:supp-core50-unseen}), scalars (Tab.~\ref*{tab:supp-core50-scalars}) and protocol.}
    \end{minipage}\par
    \vspace{1pt}{\color{black!30}\hrule height .6pt}
  \end{minipage}
  \vspace{1.6em}
}]
\appendix
\renewcommand{\thefigure}{S\arabic{figure}}
\renewcommand{\thetable}{S\arabic{table}}
\renewcommand{\theequation}{S\arabic{equation}}
\renewcommand{\theHfigure}{S\arabic{figure}}
\renewcommand{\theHtable}{S\arabic{table}}
\renewcommand{\theHequation}{S\arabic{equation}}
\setcounter{figure}{0}
\setcounter{table}{0}
\setcounter{equation}{0}

\noindent Tables cover \sprompt, \soyo, \hide and Hash on \oh (OH), \cddb (CDDB) and \dn (DN). \Cref{tab:supp-reuse,tab:supp-valcheck} concern \hide/Hash selector class scores, and \cref{sec:supp-core50} covers all four on held-out \core.
NLL denotes negative log-likelihood, and ECE denotes expected calibration error.

\Cref{tab:supp-full-OH,tab:supp-full-CDDB,tab:supp-full-DN} report AvgACC, final accuracy and average forgetting (AvgF, \cref{eq:avgf}; lower is better) for every readout in the fixed protocol, as mean $\pm$ standard deviation over five seeds. \Cref{tab:supp-ablation-final} presents the final-accuracy counterpart of \cref{tab:ablation}.
\method reduces AvgF in nine of the twelve settings; it rises by $0.6$, $0.4$ and $0.3$ points for \soyo on \oh, \soyo on \cddb and Hash on \oh.

\section{Evaluation protocol}
\label{sec:supp-protocol}
\begin{table*}[t]
\centering
\caption{\textbf{All readouts on \oh} (test, mean $\pm$ standard deviation over 5 seeds). $^\ast$\,Predictions from \hide's released, batch-dependent code; for the other methods, this row matches the one above. All mixed: modules weighted by the observer's domain posterior. $^\dagger$\,A separate policy, not \method, that selects among the four rows above it at each stage by validation loss.}
\label{tab:supp-full-OH}
\tiny
\setlength{\tabcolsep}{1.6pt}
\resizebox{\textwidth}{!}{\begin{tabular}{@{}l ccc ccc ccc ccc@{}}
\toprule
 & \multicolumn{3}{c}{\sprompt} & \multicolumn{3}{c}{\soyo} & \multicolumn{3}{c}{\hide} & \multicolumn{3}{c}{Hash} \\
\cmidrule(lr){2-4}\cmidrule(lr){5-7}\cmidrule(lr){8-10}\cmidrule(l){11-13}
Readout & AvgACC & Final & AvgF & AvgACC & Final & AvgF & AvgACC & Final & AvgF & AvgACC & Final & AvgF \\
\midrule
own readout (per image) & 84.76{\tiny$\pm$0.41} & 87.29{\tiny$\pm$0.49} & 1.06{\tiny$\pm$0.28} & 82.95{\tiny$\pm$0.88} & 85.25{\tiny$\pm$0.58} & 0.49{\tiny$\pm$0.25} & 86.05{\tiny$\pm$0.32} & 88.51{\tiny$\pm$0.29} & 1.37{\tiny$\pm$0.60} & 86.40{\tiny$\pm$0.24} & 89.07{\tiny$\pm$0.07} & 1.01{\tiny$\pm$0.31} \\
own readout (as saved)$^\ast$ & 84.76{\tiny$\pm$0.41} & 87.29{\tiny$\pm$0.49} & 1.06{\tiny$\pm$0.28} & 82.95{\tiny$\pm$0.88} & 85.25{\tiny$\pm$0.58} & 0.49{\tiny$\pm$0.25} & 86.06{\tiny$\pm$0.38} & 88.56{\tiny$\pm$0.18} & 1.36{\tiny$\pm$0.37} & 86.40{\tiny$\pm$0.24} & 89.07{\tiny$\pm$0.07} & 1.01{\tiny$\pm$0.31} \\
own route, summed over heads ($B$) & 84.76{\tiny$\pm$0.41} & 87.29{\tiny$\pm$0.49} & 1.06{\tiny$\pm$0.28} & 82.95{\tiny$\pm$0.88} & 85.25{\tiny$\pm$0.58} & 0.49{\tiny$\pm$0.25} & 86.09{\tiny$\pm$0.31} & 88.58{\tiny$\pm$0.21} & 1.31{\tiny$\pm$0.51} & 86.46{\tiny$\pm$0.26} & 89.13{\tiny$\pm$0.08} & 1.00{\tiny$\pm$0.31} \\
observer alone & 85.72{\tiny$\pm$0.00} & 87.28{\tiny$\pm$0.00} & 2.05{\tiny$\pm$0.00} & 85.72{\tiny$\pm$0.00} & 87.28{\tiny$\pm$0.00} & 2.05{\tiny$\pm$0.00} & 85.72{\tiny$\pm$0.00} & 87.28{\tiny$\pm$0.00} & 2.05{\tiny$\pm$0.00} & 85.72{\tiny$\pm$0.00} & 87.28{\tiny$\pm$0.00} & 2.05{\tiny$\pm$0.00} \\
observer selects, no evidence & 85.65{\tiny$\pm$0.35} & 88.87{\tiny$\pm$0.19} & 0.36{\tiny$\pm$0.29} & 84.08{\tiny$\pm$0.74} & 87.55{\tiny$\pm$0.29} & 0.54{\tiny$\pm$0.39} & 86.06{\tiny$\pm$0.43} & 88.46{\tiny$\pm$0.18} & 1.47{\tiny$\pm$0.34} & 86.48{\tiny$\pm$0.28} & 89.22{\tiny$\pm$0.08} & 0.86{\tiny$\pm$0.31} \\
all mixed, no evidence & 85.78{\tiny$\pm$0.47} & 89.06{\tiny$\pm$0.29} & 0.33{\tiny$\pm$0.23} & 84.33{\tiny$\pm$0.74} & 87.85{\tiny$\pm$0.27} & 0.45{\tiny$\pm$0.32} & 86.10{\tiny$\pm$0.40} & 88.65{\tiny$\pm$0.21} & 1.24{\tiny$\pm$0.31} & 86.48{\tiny$\pm$0.27} & 89.23{\tiny$\pm$0.05} & 0.83{\tiny$\pm$0.20} \\
observer selects, weight one & 86.52{\tiny$\pm$0.16} & 88.80{\tiny$\pm$0.13} & 1.27{\tiny$\pm$0.18} & 87.14{\tiny$\pm$0.34} & 89.03{\tiny$\pm$0.23} & 1.68{\tiny$\pm$0.32} & 86.96{\tiny$\pm$0.25} & 89.33{\tiny$\pm$0.24} & 1.18{\tiny$\pm$0.09} & 87.18{\tiny$\pm$0.21} & 89.37{\tiny$\pm$0.20} & 1.41{\tiny$\pm$0.34} \\
all mixed, weight one & 86.58{\tiny$\pm$0.17} & 88.94{\tiny$\pm$0.11} & 1.14{\tiny$\pm$0.15} & 87.23{\tiny$\pm$0.29} & 89.08{\tiny$\pm$0.13} & 1.68{\tiny$\pm$0.44} & 87.00{\tiny$\pm$0.25} & 89.42{\tiny$\pm$0.23} & 1.06{\tiny$\pm$0.16} & 87.18{\tiny$\pm$0.21} & 89.37{\tiny$\pm$0.22} & 1.38{\tiny$\pm$0.36} \\
observer selects, weight fitted alone & 86.16{\tiny$\pm$0.46} & 89.14{\tiny$\pm$0.26} & 0.51{\tiny$\pm$0.30} & 86.33{\tiny$\pm$0.42} & 89.01{\tiny$\pm$0.13} & 0.94{\tiny$\pm$0.50} & 86.31{\tiny$\pm$0.36} & 88.50{\tiny$\pm$0.14} & 1.59{\tiny$\pm$0.41} & 86.74{\tiny$\pm$0.45} & 89.22{\tiny$\pm$0.08} & 1.19{\tiny$\pm$0.56} \\
all mixed, weight fitted alone & 86.29{\tiny$\pm$0.47} & 89.31{\tiny$\pm$0.22} & 0.53{\tiny$\pm$0.40} & 86.59{\tiny$\pm$0.46} & 89.36{\tiny$\pm$0.17} & 0.79{\tiny$\pm$0.46} & 86.37{\tiny$\pm$0.34} & 88.72{\tiny$\pm$0.14} & 1.34{\tiny$\pm$0.32} & 86.74{\tiny$\pm$0.45} & 89.23{\tiny$\pm$0.05} & 1.15{\tiny$\pm$0.46} \\
\rowcolor{carefill!55}\methodlight & 86.71{\tiny$\pm$0.28} & 89.14{\tiny$\pm$0.21} & 1.08{\tiny$\pm$0.25} & 87.09{\tiny$\pm$0.46} & 89.20{\tiny$\pm$0.22} & 1.27{\tiny$\pm$0.26} & 86.94{\tiny$\pm$0.33} & 89.33{\tiny$\pm$0.25} & 1.15{\tiny$\pm$0.13} & 87.23{\tiny$\pm$0.21} & 89.48{\tiny$\pm$0.18} & 1.31{\tiny$\pm$0.30} \\
\rowcolor{carefill!55}\method & 86.80{\tiny$\pm$0.27} & 89.37{\tiny$\pm$0.17} & 0.96{\tiny$\pm$0.25} & 87.22{\tiny$\pm$0.49} & 89.41{\tiny$\pm$0.12} & 1.10{\tiny$\pm$0.39} & 86.98{\tiny$\pm$0.32} & 89.43{\tiny$\pm$0.25} & 1.04{\tiny$\pm$0.20} & 87.24{\tiny$\pm$0.21} & 89.46{\tiny$\pm$0.19} & 1.34{\tiny$\pm$0.33} \\
per stage the lowest validation NLL of the four fitted rows$^\dagger$ & 86.29{\tiny$\pm$0.47} & 89.31{\tiny$\pm$0.22} & 0.53{\tiny$\pm$0.40} & 86.59{\tiny$\pm$0.46} & 89.36{\tiny$\pm$0.17} & 0.79{\tiny$\pm$0.46} & 86.50{\tiny$\pm$0.31} & 88.72{\tiny$\pm$0.14} & 1.40{\tiny$\pm$0.31} & 86.86{\tiny$\pm$0.47} & 89.25{\tiny$\pm$0.06} & 1.08{\tiny$\pm$0.58} \\
\bottomrule
\end{tabular}
}
\end{table*}
\begin{table*}[t]
\centering
\caption{\textbf{All readouts on \cddb} (as \cref{tab:supp-full-OH}).}
\label{tab:supp-full-CDDB}
\tiny
\setlength{\tabcolsep}{1.6pt}
\resizebox{\textwidth}{!}{\begin{tabular}{@{}l ccc ccc ccc ccc@{}}
\toprule
 & \multicolumn{3}{c}{\sprompt} & \multicolumn{3}{c}{\soyo} & \multicolumn{3}{c}{\hide} & \multicolumn{3}{c}{Hash} \\
\cmidrule(lr){2-4}\cmidrule(lr){5-7}\cmidrule(lr){8-10}\cmidrule(l){11-13}
Readout & AvgACC & Final & AvgF & AvgACC & Final & AvgF & AvgACC & Final & AvgF & AvgACC & Final & AvgF \\
\midrule
own readout (per image) & 90.23{\tiny$\pm$0.81} & 85.60{\tiny$\pm$1.92} & 1.12{\tiny$\pm$0.19} & 89.96{\tiny$\pm$0.49} & 79.24{\tiny$\pm$0.95} & 0.18{\tiny$\pm$0.05} & 91.09{\tiny$\pm$0.31} & 86.15{\tiny$\pm$0.55} & 1.44{\tiny$\pm$0.36} & 92.37{\tiny$\pm$0.36} & 87.75{\tiny$\pm$0.88} & 1.46{\tiny$\pm$0.44} \\
own readout (as saved)$^\ast$ & 90.23{\tiny$\pm$0.81} & 85.60{\tiny$\pm$1.92} & 1.12{\tiny$\pm$0.19} & 89.96{\tiny$\pm$0.49} & 79.24{\tiny$\pm$0.95} & 0.18{\tiny$\pm$0.05} & 91.14{\tiny$\pm$0.34} & 86.39{\tiny$\pm$0.61} & 1.31{\tiny$\pm$0.43} & 92.37{\tiny$\pm$0.36} & 87.75{\tiny$\pm$0.88} & 1.46{\tiny$\pm$0.44} \\
own route, summed over heads ($B$) & 90.23{\tiny$\pm$0.81} & 85.60{\tiny$\pm$1.92} & 1.12{\tiny$\pm$0.19} & 89.96{\tiny$\pm$0.49} & 79.24{\tiny$\pm$0.95} & 0.18{\tiny$\pm$0.05} & 91.10{\tiny$\pm$0.35} & 86.19{\tiny$\pm$0.53} & 1.32{\tiny$\pm$0.37} & 92.43{\tiny$\pm$0.32} & 87.80{\tiny$\pm$0.81} & 1.47{\tiny$\pm$0.47} \\
observer alone & 89.26{\tiny$\pm$0.00} & 86.37{\tiny$\pm$0.00} & 0.61{\tiny$\pm$0.00} & 89.26{\tiny$\pm$0.00} & 86.37{\tiny$\pm$0.00} & 0.61{\tiny$\pm$0.00} & 89.26{\tiny$\pm$0.00} & 86.37{\tiny$\pm$0.00} & 0.61{\tiny$\pm$0.00} & 89.26{\tiny$\pm$0.00} & 86.37{\tiny$\pm$0.00} & 0.61{\tiny$\pm$0.00} \\
observer selects, no evidence & 91.49{\tiny$\pm$0.73} & 86.95{\tiny$\pm$1.87} & 0.35{\tiny$\pm$0.09} & 94.03{\tiny$\pm$0.53} & 86.25{\tiny$\pm$1.16} & 0.54{\tiny$\pm$0.15} & 91.12{\tiny$\pm$0.36} & 86.26{\tiny$\pm$0.55} & 1.26{\tiny$\pm$0.38} & 92.58{\tiny$\pm$0.27} & 88.56{\tiny$\pm$0.92} & 1.28{\tiny$\pm$0.49} \\
all mixed, no evidence & 91.71{\tiny$\pm$0.63} & 87.35{\tiny$\pm$1.74} & 0.40{\tiny$\pm$0.18} & 94.20{\tiny$\pm$0.58} & 86.63{\tiny$\pm$1.49} & 0.46{\tiny$\pm$0.15} & 91.11{\tiny$\pm$0.35} & 86.26{\tiny$\pm$0.53} & 1.24{\tiny$\pm$0.42} & 92.57{\tiny$\pm$0.29} & 88.60{\tiny$\pm$0.93} & 1.18{\tiny$\pm$0.50} \\
observer selects, weight one & 91.75{\tiny$\pm$0.28} & 88.13{\tiny$\pm$0.44} & 0.60{\tiny$\pm$0.16} & 95.64{\tiny$\pm$0.26} & 89.72{\tiny$\pm$0.52} & 0.75{\tiny$\pm$0.30} & 90.96{\tiny$\pm$0.21} & 86.58{\tiny$\pm$0.31} & 0.99{\tiny$\pm$0.24} & 91.94{\tiny$\pm$0.23} & 87.50{\tiny$\pm$0.28} & 0.95{\tiny$\pm$0.32} \\
all mixed, weight one & 91.74{\tiny$\pm$0.33} & 88.16{\tiny$\pm$0.49} & 0.62{\tiny$\pm$0.08} & 95.65{\tiny$\pm$0.20} & 89.81{\tiny$\pm$0.33} & 0.86{\tiny$\pm$0.34} & 90.95{\tiny$\pm$0.22} & 86.55{\tiny$\pm$0.33} & 1.02{\tiny$\pm$0.29} & 91.92{\tiny$\pm$0.24} & 87.50{\tiny$\pm$0.29} & 0.94{\tiny$\pm$0.37} \\
observer selects, weight fitted alone & 91.83{\tiny$\pm$0.65} & 86.95{\tiny$\pm$1.87} & 1.52{\tiny$\pm$0.28} & 95.00{\tiny$\pm$0.36} & 86.25{\tiny$\pm$1.16} & 5.03{\tiny$\pm$1.16} & 91.17{\tiny$\pm$0.31} & 86.26{\tiny$\pm$0.55} & 1.35{\tiny$\pm$0.27} & 92.55{\tiny$\pm$0.28} & 88.56{\tiny$\pm$0.92} & 1.24{\tiny$\pm$0.37} \\
all mixed, weight fitted alone & 92.01{\tiny$\pm$0.65} & 87.35{\tiny$\pm$1.74} & 1.47{\tiny$\pm$0.32} & 95.12{\tiny$\pm$0.42} & 86.63{\tiny$\pm$1.49} & 4.80{\tiny$\pm$0.96} & 91.17{\tiny$\pm$0.30} & 86.26{\tiny$\pm$0.53} & 1.33{\tiny$\pm$0.27} & 92.53{\tiny$\pm$0.31} & 88.60{\tiny$\pm$0.93} & 1.16{\tiny$\pm$0.36} \\
\rowcolor{carefill!55}\methodlight & 91.77{\tiny$\pm$0.29} & 88.09{\tiny$\pm$0.52} & 0.47{\tiny$\pm$0.29} & 95.62{\tiny$\pm$0.30} & 89.77{\tiny$\pm$0.79} & 0.69{\tiny$\pm$0.36} & 90.91{\tiny$\pm$0.25} & 86.58{\tiny$\pm$0.45} & 0.86{\tiny$\pm$0.22} & 92.06{\tiny$\pm$0.34} & 88.22{\tiny$\pm$0.83} & 0.69{\tiny$\pm$0.47} \\
\rowcolor{carefill!55}\method & 91.87{\tiny$\pm$0.43} & 88.34{\tiny$\pm$0.75} & 0.40{\tiny$\pm$0.18} & 95.68{\tiny$\pm$0.31} & 90.01{\tiny$\pm$0.85} & 0.55{\tiny$\pm$0.35} & 90.90{\tiny$\pm$0.25} & 86.57{\tiny$\pm$0.44} & 0.86{\tiny$\pm$0.21} & 92.03{\tiny$\pm$0.35} & 88.24{\tiny$\pm$0.78} & 0.69{\tiny$\pm$0.46} \\
per stage the lowest validation NLL of the four fitted rows$^\dagger$ & 92.21{\tiny$\pm$0.48} & 88.34{\tiny$\pm$0.75} & 0.71{\tiny$\pm$0.29} & 95.80{\tiny$\pm$0.30} & 90.01{\tiny$\pm$0.85} & 0.66{\tiny$\pm$0.40} & 91.24{\tiny$\pm$0.27} & 86.58{\tiny$\pm$0.45} & 1.11{\tiny$\pm$0.28} & 92.46{\tiny$\pm$0.25} & 88.22{\tiny$\pm$0.83} & 1.23{\tiny$\pm$0.52} \\
\bottomrule
\end{tabular}
}
\end{table*}
\begin{table*}[t]
\centering
\caption{\textbf{All readouts on \dn} (as \cref{tab:supp-full-OH}).}
\label{tab:supp-full-DN}
\tiny
\setlength{\tabcolsep}{1.6pt}
\resizebox{\textwidth}{!}{\begin{tabular}{@{}l ccc ccc ccc ccc@{}}
\toprule
 & \multicolumn{3}{c}{\sprompt} & \multicolumn{3}{c}{\soyo} & \multicolumn{3}{c}{\hide} & \multicolumn{3}{c}{Hash} \\
\cmidrule(lr){2-4}\cmidrule(lr){5-7}\cmidrule(lr){8-10}\cmidrule(l){11-13}
Readout & AvgACC & Final & AvgF & AvgACC & Final & AvgF & AvgACC & Final & AvgF & AvgACC & Final & AvgF \\
\midrule
own readout (per image) & 65.51{\tiny$\pm$0.10} & 65.81{\tiny$\pm$0.03} & 1.47{\tiny$\pm$0.07} & 69.33{\tiny$\pm$0.08} & 69.91{\tiny$\pm$0.08} & 1.36{\tiny$\pm$0.05} & 65.06{\tiny$\pm$0.08} & 65.99{\tiny$\pm$0.06} & 1.60{\tiny$\pm$0.04} & 62.42{\tiny$\pm$0.61} & 58.89{\tiny$\pm$0.70} & 11.98{\tiny$\pm$0.85} \\
own readout (as saved)$^\ast$ & 65.51{\tiny$\pm$0.10} & 65.81{\tiny$\pm$0.03} & 1.47{\tiny$\pm$0.07} & 69.33{\tiny$\pm$0.08} & 69.91{\tiny$\pm$0.08} & 1.36{\tiny$\pm$0.05} & 64.54{\tiny$\pm$0.08} & 64.51{\tiny$\pm$0.08} & 2.02{\tiny$\pm$0.06} & 62.42{\tiny$\pm$0.61} & 58.89{\tiny$\pm$0.70} & 11.98{\tiny$\pm$0.85} \\
own route, summed over heads ($B$) & 65.51{\tiny$\pm$0.10} & 65.81{\tiny$\pm$0.03} & 1.47{\tiny$\pm$0.07} & 69.33{\tiny$\pm$0.08} & 69.91{\tiny$\pm$0.08} & 1.36{\tiny$\pm$0.05} & 65.06{\tiny$\pm$0.08} & 66.00{\tiny$\pm$0.06} & 1.59{\tiny$\pm$0.04} & 62.48{\tiny$\pm$0.60} & 58.98{\tiny$\pm$0.70} & 11.89{\tiny$\pm$0.85} \\
observer alone & 66.05{\tiny$\pm$0.00} & 66.69{\tiny$\pm$0.00} & 0.48{\tiny$\pm$0.00} & 66.05{\tiny$\pm$0.00} & 66.69{\tiny$\pm$0.00} & 0.48{\tiny$\pm$0.00} & 66.05{\tiny$\pm$0.00} & 66.69{\tiny$\pm$0.00} & 0.48{\tiny$\pm$0.00} & 66.05{\tiny$\pm$0.00} & 66.69{\tiny$\pm$0.00} & 0.48{\tiny$\pm$0.00} \\
observer selects, no evidence & 67.06{\tiny$\pm$0.07} & 68.00{\tiny$\pm$0.07} & 0.55{\tiny$\pm$0.02} & 70.12{\tiny$\pm$0.08} & 71.13{\tiny$\pm$0.09} & 0.78{\tiny$\pm$0.07} & 65.05{\tiny$\pm$0.09} & 66.02{\tiny$\pm$0.08} & 1.54{\tiny$\pm$0.04} & 62.45{\tiny$\pm$0.60} & 58.93{\tiny$\pm$0.68} & 11.88{\tiny$\pm$0.85} \\
all mixed, no evidence & 67.16{\tiny$\pm$0.08} & 68.12{\tiny$\pm$0.07} & 0.50{\tiny$\pm$0.03} & 70.23{\tiny$\pm$0.09} & 71.26{\tiny$\pm$0.09} & 0.73{\tiny$\pm$0.07} & 65.09{\tiny$\pm$0.09} & 66.06{\tiny$\pm$0.09} & 1.52{\tiny$\pm$0.04} & 62.47{\tiny$\pm$0.60} & 58.96{\tiny$\pm$0.69} & 11.87{\tiny$\pm$0.86} \\
observer selects, weight one & 67.59{\tiny$\pm$0.02} & 67.95{\tiny$\pm$0.03} & 0.98{\tiny$\pm$0.03} & 69.56{\tiny$\pm$0.03} & 69.55{\tiny$\pm$0.03} & 1.63{\tiny$\pm$0.02} & 67.58{\tiny$\pm$0.05} & 68.30{\tiny$\pm$0.04} & 0.85{\tiny$\pm$0.04} & 67.86{\tiny$\pm$0.08} & 68.20{\tiny$\pm$0.08} & 2.03{\tiny$\pm$0.12} \\
all mixed, weight one & 67.62{\tiny$\pm$0.02} & 68.00{\tiny$\pm$0.03} & 0.95{\tiny$\pm$0.03} & 69.58{\tiny$\pm$0.03} & 69.59{\tiny$\pm$0.04} & 1.59{\tiny$\pm$0.01} & 67.62{\tiny$\pm$0.04} & 68.37{\tiny$\pm$0.04} & 0.79{\tiny$\pm$0.04} & 67.87{\tiny$\pm$0.08} & 68.20{\tiny$\pm$0.09} & 2.02{\tiny$\pm$0.13} \\
observer selects, weight fitted alone & 67.07{\tiny$\pm$0.09} & 68.00{\tiny$\pm$0.07} & 0.56{\tiny$\pm$0.04} & 70.12{\tiny$\pm$0.08} & 71.13{\tiny$\pm$0.09} & 0.78{\tiny$\pm$0.07} & 65.05{\tiny$\pm$0.09} & 66.02{\tiny$\pm$0.08} & 1.54{\tiny$\pm$0.04} & 62.45{\tiny$\pm$0.60} & 58.93{\tiny$\pm$0.68} & 11.88{\tiny$\pm$0.85} \\
all mixed, weight fitted alone & 67.17{\tiny$\pm$0.09} & 68.12{\tiny$\pm$0.07} & 0.51{\tiny$\pm$0.06} & 70.23{\tiny$\pm$0.09} & 71.26{\tiny$\pm$0.09} & 0.73{\tiny$\pm$0.07} & 65.09{\tiny$\pm$0.09} & 66.06{\tiny$\pm$0.09} & 1.52{\tiny$\pm$0.04} & 62.47{\tiny$\pm$0.60} & 58.96{\tiny$\pm$0.69} & 11.87{\tiny$\pm$0.86} \\
\rowcolor{carefill!55}\methodlight & 68.57{\tiny$\pm$0.03} & 69.18{\tiny$\pm$0.05} & 0.80{\tiny$\pm$0.05} & 71.44{\tiny$\pm$0.05} & 71.97{\tiny$\pm$0.09} & 1.17{\tiny$\pm$0.04} & 67.63{\tiny$\pm$0.06} & 68.37{\tiny$\pm$0.05} & 1.11{\tiny$\pm$0.01} & 67.71{\tiny$\pm$0.12} & 67.61{\tiny$\pm$0.12} & 3.41{\tiny$\pm$0.18} \\
\rowcolor{carefill!55}\method & 68.64{\tiny$\pm$0.04} & 69.29{\tiny$\pm$0.05} & 0.75{\tiny$\pm$0.05} & 71.55{\tiny$\pm$0.05} & 72.15{\tiny$\pm$0.08} & 1.07{\tiny$\pm$0.04} & 67.68{\tiny$\pm$0.06} & 68.46{\tiny$\pm$0.07} & 1.09{\tiny$\pm$0.03} & 67.73{\tiny$\pm$0.13} & 67.61{\tiny$\pm$0.13} & 3.42{\tiny$\pm$0.19} \\
per stage the lowest validation NLL of the four fitted rows$^\dagger$ & 67.17{\tiny$\pm$0.09} & 68.12{\tiny$\pm$0.07} & 0.51{\tiny$\pm$0.06} & 70.23{\tiny$\pm$0.09} & 71.26{\tiny$\pm$0.09} & 0.73{\tiny$\pm$0.07} & 66.85{\tiny$\pm$0.07} & 68.46{\tiny$\pm$0.07} & 0.78{\tiny$\pm$0.05} & 66.25{\tiny$\pm$0.32} & 67.62{\tiny$\pm$0.13} & 3.09{\tiny$\pm$0.18} \\
\bottomrule
\end{tabular}
}
\end{table*}
\begin{table*}[t]
\centering
\caption{\textbf{Every run}: the difference between \method and the method's own readout (test, points), by seed, with the number of seeds improved.}
\label{tab:supp-runs}
\scriptsize
\setlength{\tabcolsep}{3.2pt}
\begin{tabular}{@{}ll ccccc c ccccc c@{}}
\toprule
 & & \multicolumn{6}{c}{AvgACC} & \multicolumn{6}{c}{final accuracy} \\
\cmidrule(lr){3-8}\cmidrule(l){9-14}
Method & Data & seed 0 & seed 1 & seed 2 & seed 3 & seed 4 & higher & seed 0 & seed 1 & seed 2 & seed 3 & seed 4 & higher \\
\midrule
\sprompt & OH & +2.18 & +1.95 & +2.38 & +1.74 & +1.94 & 5/5 & +2.44 & +1.94 & +2.78 & +1.98 & +1.28 & 5/5 \\
 & CDDB & +1.86 & +1.18 & +1.15 & +2.69 & +1.34 & 5/5 & +3.05 & +2.23 & +1.08 & +5.47 & +1.87 & 5/5 \\
 & DN & +3.16 & +3.22 & +3.04 & +3.09 & +3.12 & 5/5 & +3.41 & +3.47 & +3.54 & +3.53 & +3.45 & 5/5 \\
\midrule
\soyo & OH & +4.09 & +4.31 & +4.85 & +4.91 & +3.22 & 5/5 & +3.82 & +4.43 & +4.94 & +3.96 & +3.63 & 5/5 \\
 & CDDB & +5.44 & +6.10 & +6.03 & +5.74 & +5.26 & 5/5 & +10.18 & +11.58 & +11.10 & +10.99 & +10.02 & 5/5 \\
 & DN & +2.22 & +2.27 & +2.29 & +2.22 & +2.09 & 5/5 & +2.17 & +2.34 & +2.24 & +2.36 & +2.13 & 5/5 \\
\midrule
\hide & OH & +1.40 & +0.72 & +0.52 & +0.77 & +1.24 & 5/5 & +1.13 & +0.43 & +1.22 & +0.41 & +1.41 & 5/5 \\
 & CDDB & $-$0.19 & $-$0.25 & $-$0.26 & $-$0.19 & $-$0.07 & 0/5 & +0.09 & +0.11 & +0.86 & +0.41 & +0.61 & 5/5 \\
 & DN & +2.64 & +2.69 & +2.59 & +2.63 & +2.56 & 5/5 & +2.47 & +2.45 & +2.46 & +2.49 & +2.45 & 5/5 \\
\midrule
Hash & OH & +1.09 & +0.72 & +0.69 & +0.80 & +0.92 & 5/5 & +0.51 & +0.41 & +0.66 & +0.42 & $-$0.04 & 4/5 \\
 & CDDB & $-$0.65 & +0.16 & $-$0.41 & $-$0.18 & $-$0.62 & 1/5 & $-$0.01 & +1.82 & $-$0.16 & +0.99 & $-$0.24 & 2/5 \\
 & DN & +4.81 & +5.41 & +4.90 & +5.44 & +6.00 & 5/5 & +7.78 & +8.86 & +8.68 & +9.11 & +9.20 & 5/5 \\
\midrule
\multicolumn{7}{@{}l}{All 60 runs} & 51/60 & \multicolumn{5}{c}{} & 56/60 \\
\bottomrule
\end{tabular}

\end{table*}
\begin{table*}[t]
\centering
\caption{\textbf{Final-accuracy counterpart of \cref{tab:ablation}} (test, mean over 5 seeds). First row: the method's own readout; other rows: changes from it in points. \Cref{tab:supp-reuse} reports the selectors' own class scores for \hide and Hash.}
\label{tab:supp-ablation-final}
\scriptsize
\setlength{\tabcolsep}{3.9pt}
\begin{tabular}{@{}l ccc ccc ccc ccc c@{}}
\toprule
 & \multicolumn{3}{c}{\sprompt} & \multicolumn{3}{c}{\soyo} & \multicolumn{3}{c}{\hide} & \multicolumn{3}{c}{Hash} & \\
\cmidrule(lr){2-4}\cmidrule(lr){5-7}\cmidrule(lr){8-10}\cmidrule(lr){11-13}
Readout & OH & CDDB & DN & OH & CDDB & DN & OH & CDDB & DN & OH & CDDB & DN & mean \\
\midrule
Own readout (final accuracy) & 87.29 & 85.60 & 65.81 & 85.25 & 79.24 & 69.91 & 88.51 & 86.15 & 65.99 & 89.07 & 87.75 & 58.89 & \\
\midrule
\multicolumn{14}{@{}l}{\emph{Components: routing, observer evidence and their combination}} \\
\quad routing only: one module & +1.58 & +1.35 & +2.19 & +2.30 & +7.01 & +1.23 & $-$0.04 & +0.11 & +0.02 & +0.15 & +0.80 & +0.05 & +1.40 \\
\quad routing only: all modules & +1.77 & +1.75 & +2.32 & +2.60 & +7.39 & +1.35 & +0.14 & +0.11 & +0.07 & +0.16 & +0.84 & +0.07 & +1.55 \\
\quad observer evidence: own route, separate temperatures & +2.12 & +1.65 & +3.19 & +3.95 & +1.48 & +2.25 & +0.99 & +0.36 & +2.62 & +0.40 & +0.07 & +8.78 & +2.32 \\
\quad observer alone & $-$0.01 & +0.76 & +0.88 & +2.03 & +7.13 & $-$3.22 & $-$1.22 & +0.21 & +0.70 & $-$1.78 & $-$1.39 & +7.80 & +0.99 \\
\rowcolor{carefill!55}\quad both: all modules (\method) & +2.08 & +2.74 & +3.48 & +4.16 & +10.77 & +2.25 & +0.92 & +0.41 & +2.46 & +0.39 & +0.48 & +8.73 & +3.24 \\
\rowcolor{carefill!55}\quad both: one module (\methodlight) & +1.85 & +2.48 & +3.37 & +3.95 & +10.53 & +2.07 & +0.82 & +0.43 & +2.38 & +0.41 & +0.47 & +8.72 & +3.12 \\
\midrule
\multicolumn{14}{@{}l}{\emph{Other module readouts}} \\
\quad two runs averaged (2$\times$ modules) & +1.55 & +1.40 & +1.20 & +2.02 & +0.18 & +1.39 & +0.82 & +0.13 & +0.91 & +0.41 & +0.98 & +1.46 & +1.04 \\
\quad mixture rule of BPG~\cite{wang2026bpg} & +0.53 & $-$0.86 & +0.59 & +0.77 & +4.28 & $-$0.10 & +0.19 & +0.08 & $-$1.32 & +0.16 & +0.27 & $-$0.09 & +0.38 \\
\midrule
\multicolumn{14}{@{}l}{\emph{Evidence-weight fits: all modules mixed by the observer}} \\
\quad weight one & +1.65 & +2.56 & +2.19 & +3.83 & +10.57 & $-$0.32 & +0.92 & +0.40 & +2.38 & +0.31 & $-$0.26 & +9.32 & +2.80 \\
\quad a weight fitted alone & +2.03 & +1.75 & +2.32 & +4.11 & +7.39 & +1.35 & +0.22 & +0.11 & +0.07 & +0.16 & +0.84 & +0.07 & +1.70 \\
\quad a weight and a temperature fitted jointly & +2.35 & +1.75 & +3.66 & +4.16 & +7.39 & +2.74 & +0.97 & +0.11 & +2.35 & +0.64 & +0.84 & +7.00 & +2.83 \\
\bottomrule
\end{tabular}

\end{table*}

\subsection{Evaluation metrics}
\label{sec:supp-metrics}
For $N$ sequential domains, let $a_{t,j}$ denote test accuracy (\%) on domain $j$ after stage $t$, and $A_t=\frac{1}{t}\sum_{j=1}^{t}a_{t,j}$ the seen-domain mean. All reported accuracies and image fractions give domains equal weight.
We report
\begin{equation}
\mathrm{AvgACC}=\frac{1}{N}\sum_{t=1}^{N}A_t,\qquad
\mathrm{Final}=A_N,
\label{eq:avgacc}
\end{equation}
\begin{equation}
\mathrm{AvgF}=\frac{1}{N-1}\sum_{j=1}^{N-1}\Bigl(\max_{j\le t\le N}a_{t,j}-a_{N,j}\Bigr).
\label{eq:avgf}
\end{equation}
AvgACC averages across stages; Final averages seen-domain accuracy after the last stage.
AvgF (average forgetting) measures each earlier domain's drop from best to final accuracy; lower is better.

\subsection{Implementation and evaluation details}
\label{sec:supp-implementation}
\paragraph{What is reused.}
For every method, benchmark and seed (0--4), we reuse the validation/test outputs saved from each checkpoint: module posteriors and selector inputs for \sprompt and \soyo, or prompt-route and selector outputs for \hide and Hash.
No module retraining or new backbone inference is required.
We use one observer per benchmark (seed 0) across all sixty runs; standard deviations reflect only module seeds.

\paragraph{Benchmark.}
All methods are initialised from the same pre-trained checkpoint (ViT-B/16, ImageNet-21K pre-training with ImageNet-1K fine-tuning, $224{\times}224$ images) and share data splits (\cref{tab:supp-splits}), domain order (\oh: Art, Clipart, Product, Real World; \cddb: GauGAN, BigGAN, WildDeepfake, WhichFaceIsReal, SAN; \dn: clipart, infograph, painting, quickdraw, real, sketch) and stage budget (batches of 128 images and 15 epochs, as in DUCT~\cite{zhou2025duct}). Prompt methods use Adam with initial learning rate $10^{-3}$ and a prompt length of 8, as in CODA-Prompt~\cite{smith2023coda}; the optimiser and learning rate apply to every training phase, including selector and alignment phases. Schedules, weight decay and auxiliary-phase epochs remain method-specific (\cref{tab:supp-settings}). We use last-epoch checkpoints and a shared label space.
We adapt the four official implementations to this shared protocol, which differs from the settings in the original papers. For each method and seed, matched readout comparisons reuse the same backbone, data splits, domain order and trained checkpoints.

\paragraph{Module posterior conversion.}
\label{supp:module-posteriors}
For \sprompt and \soyo, $p_d$ is module $d$'s $C$-class softmax.
For \hide and Hash route $d$, $\ell^{(d)}_{j,y}(\bx)$ denotes the shared head's logit for class $y\in\Y$ and head domain $j\in\{1,\dots,t\}$, an index distinct from $d$.
The native class score is $b_d(y\mid\bx)=\max_j\ell^{(d)}_{j,y}(\bx)$.
\method and \methodlight apply one softmax over all available head-domain--class pairs and sum over $j$ for $p_d(y\mid\bx)$, separately per route before selection or mixing.

\paragraph{Observer.}
At each stage, the observer is trained for $30$ epochs with Adam (learning rate $10^{-3}$, cosine decay). Each epoch uses $640$ features per (domain, class) pair, sampled from the stored Gaussians with the shrunk covariances of \cref{eq:shrink}. Parameters carry over between stages, and pairs without training images are masked.
Sampling uses Cholesky factors of the symmetrised shrunk covariances plus a small jitter $\epsilon I_r$ ($\epsilon\ge10^{-4}$; $I_r$: $r\times r$ identity).

\paragraph{Pooled covariance.}
Let $\mathcal{C}_t^+=\{c:n_{t,c}>0\}$ be the classes with training images in domain $t$.
For $n_{t,c}>1$, $\bSigma_{t,c}$ is the sample covariance with denominator $n_{t,c}-1$; for $n_{t,c}=1$ it is zero.
The pooled within-domain covariance used in \cref{eq:shrink} is
\begin{equation}
\bar{\bSigma}_t=
\frac{\sum_{c\in\mathcal{C}_t^+}(n_{t,c}-1)\bSigma_{t,c}}
{\max\bigl\{1,\sum_{c\in\mathcal{C}_t^+}(n_{t,c}-1)\bigr\}}.
\label{eq:supp-pooled-covariance}
\end{equation}
It weights each class covariance by its residual degrees of freedom and excludes differences between class means.

\paragraph{Fitting.}
All fits use only domain $t$'s validation images.
We fit $T_t$ by minimising NLL for the observer's class posterior over $200$ logarithmically spaced values in $[0.5,50]$.
With the domain posterior fixed, $\tau_t$ and $\tau^{\rm L}_t$ minimise NLL for the module mixture and the observer-selected module, respectively, over $201$ values in $[0.05,20]$.
The weight-only control minimises the NLL of $\log m_t+\lambda_t\log q_t(y\mid\bx)$ on the same images, searching $\lambda_t\in\{0\}\cup\{10^{-1.5},\dots,10^{1.5}\}$ ($61$ logarithmic values).
\Cref{tab:supp-scalars} reports the seed means of these scalars for the mixed-module readout ($T_t$, $\tau_t$, $w_t$, $\lambda_t$). The diagnostic test-optimal weights in \cref{fig:calibration} are searched over $[0,3]$.
During development on \oh, \cddb and \dn, the form of \method was chosen with test results of candidate forms in view; the module temperature was added after a trial on newest-domain test images. Apart from the diagnostic test-optimal weights in \cref{sec:exp-calibration} and \cref{sec:supp-reuse}, all temperatures and control weights in the reported results were then fitted on newest-domain validation images and fixed before test prediction.

\paragraph{Test images.}
Images are duplicates if their files or same-size decoded pixels are identical. Training images take precedence over validation images, and both take precedence over test images.
On \oh this removes 76 validation and 109 test images (2,449 of 2,558 test images remain), the same for every readout; \cddb and \dn contain no duplicates under this rule.

\paragraph{The baseline of \hide.}
In \hide's released prompt module, the arrangement of a test batch's prefixes can assign one image the prefixes of another when the batch uses multiple prompts.
Its predictions therefore depend on the batch.
Our baseline processes each image through the route chosen by its selector. \Cref{tab:supp-full-OH,tab:supp-full-CDDB,tab:supp-full-DN} separately report the batch-dependent predictions as ``own readout (as saved)''.
These predictions differ by at most $0.24$ points on \oh and \cddb and are $0.5$ (AvgACC) and $1.5$ (final) points lower on \dn.

\section{Complete results}
\label{sec:supp-results}
\begin{figure}[t]
    \centering
    \includegraphics[width=\linewidth]{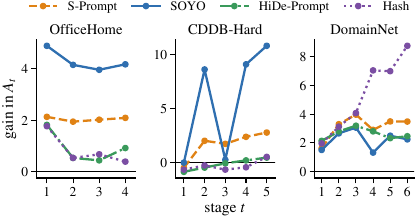}
    \caption{\textbf{Gain after each stage} (test, mean of 5 seeds): the change in $A_t$ (\cref{sec:supp-metrics}) from the method's own readout to \method. Each curve's mean gives the AvgACC gain in Tab.~\ref{tab:main}; its last point gives the final-accuracy gain.}
    \label{fig:stages}
\end{figure}
\begin{figure}[t]
    \centering
    \includegraphics[width=\linewidth]{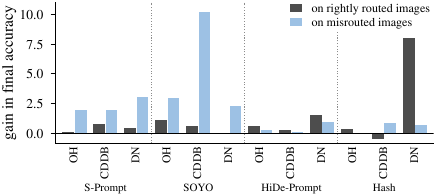}
    \caption{\textbf{Where the gain arises} (test, 5 seeds, last stage): contributions to \method's final-accuracy gain from images that the method's own selector routes correctly or not, each expressed as a share of all images. The two bars sum to the gain in \cref{tab:main}.}
    \label{fig:supp-analysis}
\end{figure}
\begin{table*}[t]
\centering
\caption{\textbf{Scalars fitted on newest-domain validation images} at each stage, averaged over 5 seeds. $|\mathcal{V}_t|$: number of validation images; $T_t$: observer temperature. S-P: \sprompt; HiDe: \hide.}
\label{tab:supp-scalars}
\scriptsize
\setlength{\tabcolsep}{3pt}
\begin{tabular}{@{}ll cc cccc cccc cccc@{}}
\toprule
 & & & & \multicolumn{4}{c}{$\tau_t$ (\method)} & \multicolumn{4}{c}{$w_t=\tau_t/T_t$} & \multicolumn{4}{c}{$\lambda_t$ (fitted alone)} \\
\cmidrule(lr){5-8}\cmidrule(lr){9-12}\cmidrule(l){13-16}
Data & $t$ & $|\mathcal{V}_t|$ & $T_t$ & S-P & SOYO & HiDe & Hash & S-P & SOYO & HiDe & Hash & S-P & SOYO & HiDe & Hash \\
\midrule
OH & 1 & 320 & 1.55 & 1.07 & 1.09 & 1.16 & 1.15 & 0.69 & 0.70 & 0.75 & 0.74 & 0.17 & 0.33 & 0.17 & 0.16 \\
 & 2 & 607 & 1.96 & 1.08 & 1.08 & 1.77 & 1.77 & 0.55 & 0.55 & 0.90 & 0.90 & 0.08 & 0.14 & 0.00 & 0.00 \\
 & 3 & 597 & 1.91 & 1.13 & 1.17 & 1.80 & 1.76 & 0.59 & 0.61 & 0.94 & 0.92 & 0.03 & 0.11 & 0.00 & 0.00 \\
 & 4 & 618 & 1.87 & 1.06 & 1.08 & 1.65 & 1.66 & 0.56 & 0.58 & 0.88 & 0.89 & 0.07 & 0.16 & 0.01 & 0.00 \\
\midrule
CDDB & 1 & 800 & 0.79 & 0.80 & 0.82 & 0.93 & 0.89 & 1.01 & 1.04 & 1.17 & 1.12 & 0.29 & 0.66 & 0.15 & 0.16 \\
 & 2 & 320 & 0.93 & 0.89 & 0.89 & 1.08 & 0.96 & 0.95 & 0.95 & 1.15 & 1.03 & 0.28 & 0.77 & 0.13 & 0.03 \\
 & 3 & 827 & 1.10 & 1.03 & 1.16 & 1.13 & 1.15 & 0.94 & 1.06 & 1.03 & 1.05 & 0.13 & 0.15 & 0.02 & 0.01 \\
 & 4 & 160 & 1.00 & 0.89 & 0.60 & 1.21 & 1.06 & 0.89 & 0.60 & 1.20 & 1.06 & 0.48 & 0.89 & 0.18 & 0.09 \\
 & 5 & 33 & 50.00 & 20.00 & 18.49 & 20.00 & 20.00 & 0.40 & 0.37 & 0.40 & 0.40 & 0.00 & 0.00 & 0.00 & 0.00 \\
\midrule
DN & 1 & 3,357 & 3.11 & 1.30 & 1.49 & 1.39 & 1.43 & 0.42 & 0.48 & 0.45 & 0.46 & 0.01 & 0.00 & 0.00 & 0.00 \\
 & 2 & 3,601 & 4.01 & 1.33 & 1.52 & 2.44 & 2.46 & 0.33 & 0.38 & 0.61 & 0.61 & 0.00 & 0.00 & 0.00 & 0.00 \\
 & 3 & 5,042 & 5.81 & 1.41 & 1.60 & 2.96 & 2.98 & 0.24 & 0.27 & 0.51 & 0.51 & 0.00 & 0.00 & 0.00 & 0.00 \\
 & 4 & 12,075 & 3.11 & 1.16 & 1.27 & 1.71 & 1.70 & 0.37 & 0.41 & 0.55 & 0.55 & 0.00 & 0.00 & 0.00 & 0.00 \\
 & 5 & 12,083 & 7.67 & 1.45 & 1.62 & 3.22 & 2.96 & 0.19 & 0.21 & 0.42 & 0.39 & 0.00 & 0.00 & 0.00 & 0.00 \\
 & 6 & 4,817 & 6.52 & 1.43 & 1.62 & 3.22 & 3.28 & 0.22 & 0.25 & 0.49 & 0.50 & 0.00 & 0.00 & 0.00 & 0.00 \\
\bottomrule
\end{tabular}

\end{table*}
\begin{table}[t]
\centering
\caption{\textbf{Per-setting diagnostics after the last stage} (test, mean over 5 seeds, domains weighted equally). Right on own errors: share of the own readout's errors classified correctly. ECE: expected calibration error; module ECE is that of the observer-weighted mixture.}
\label{tab:supp-diag}
\scriptsize
\setlength{\tabcolsep}{2.2pt}
\resizebox{\linewidth}{!}{\begin{tabular}{@{}ll cc cc cc@{}}
\toprule
 & & \multicolumn{2}{c}{true domain named (\%)} & \multicolumn{2}{c}{right on own errors (\%)} & \multicolumn{2}{c}{module ECE (\%)} \\
\cmidrule(lr){3-4}\cmidrule(lr){5-6}\cmidrule(l){7-8}
Method & Data & own selector & observer & observer & \method & as trained & with $\tau_t$ \\
\midrule
\sprompt & OH & 66.1 & 80.2 & 32.5 & 33.2 & 3.3 & 3.4 \\
 & CDDB & 87.1 & 93.5 & 41.3 & 31.7 & 6.4 & 33.5 \\
 & DN & 80.4 & 84.3 & 22.8 & 20.4 & 8.0 & 4.3 \\
\midrule
\soyo & OH & 68.6 & 80.2 & 43.2 & 43.0 & 3.2 & 3.2 \\
 & CDDB & 62.4 & 93.5 & 71.4 & 64.0 & 6.4 & 31.3 \\
 & DN & 84.0 & 84.3 & 23.0 & 21.6 & 10.3 & 3.9 \\
\midrule
\hide & OH & 81.6 & 80.2 & 22.8 & 21.1 & 7.4 & 4.7 \\
 & CDDB & 91.6 & 93.5 & 21.6 & 8.4 & 6.6 & 31.3 \\
 & DN & 85.7 & 84.3 & 20.1 & 15.4 & 24.2 & 9.8 \\
\midrule
Hash & OH & 81.9 & 80.2 & 19.8 & 15.9 & 7.1 & 4.4 \\
 & CDDB & 92.0 & 93.5 & 22.9 & 12.9 & 5.0 & 33.1 \\
 & DN & 85.8 & 84.3 & 32.3 & 25.8 & 28.8 & 7.5 \\
\bottomrule
\end{tabular}
}
\end{table}
\begin{figure}[t]
    \centering
    \includegraphics[width=\linewidth]{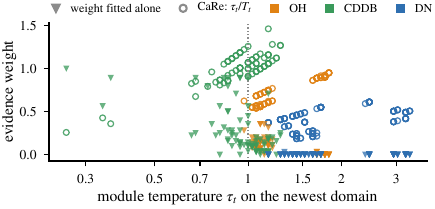}
    \caption{\textbf{Why the weight-only fit collapses} (newest-domain validation images; one point per stage and run, excluding the last \cddb stage). Triangles: evidence weight fitted alone by the combined score's likelihood. Circles: \method's weight $\tau_t/T_t$.}
    \label{fig:supp-collapse}
\end{figure}
\Cref{tab:supp-runs} gives the change for every run. Final accuracy improves with \method in 56 of the 60 runs (all except three Hash seeds on \cddb and one on \oh). AvgACC rises in 51 runs; the exceptions are \hide and Hash on \cddb, apart from one Hash seed.
\Cref{fig:stages} shows gains of $1.5$--$4.9$ points in $A_1$ on \oh and \dn, before routing is needed. On \cddb, class evidence reduces first-stage accuracy by up to $0.9$ points; every method's gain is largest at the last stage. For Hash on \dn, which forgets most, the gain grows from $2.0$ to $8.7$ points across the sequence.
\Cref{fig:supp-analysis} breaks down the final-accuracy gain discussed in \cref{sec:exp-ablation}. For \sprompt and \soyo, misrouted images contribute $+1.9$ to $+10.2$ points, versus $-0.1$ to $+1.2$ from correctly routed images. For \hide and Hash on \oh and \dn, correctly routed images contribute $+0.4$ to $+8.0$ points, versus $0.0$ to $+0.9$ from misrouted images.
The last row of \cref{tab:supp-full-OH,tab:supp-full-CDDB,tab:supp-full-DN} reports a separate policy that selects the fitted readout with the lowest combined validation loss at each stage. It chooses the weight-only fit at 227 of the 300 stages.

\section{Diagnostics and fitted scalars}
\label{sec:supp-scalars}

\Cref{tab:supp-diag} reports last-stage domain accuracy for each method's selector and the observer, the fractions of baseline errors corrected by the observer alone and by \method, and the mixed modules' calibration error before and after applying $\tau_t$. On \cddb, applying $\tau_t$ leaves a high calibration error because the last-stage $\tau_t$ fit reaches or approaches its grid limit.

\Cref{tab:supp-scalars} reports seed-averaged values at every stage: the observer temperature, \method's module temperature, their ratio $w_t=\tau_t/T_t$, and the weight-only fit $\lambda_t$. The observer has one temperature per benchmark and stage, shared across methods.
From the second stage onward, \hide and Hash have $\tau_t>1.5$ on \oh and \dn. For \sprompt and \soyo, $\tau_t$ is at most $1.62$ on average, except at the last \cddb stage.
Zero values of the weight-only fit $\lambda_t$ cluster where modules are over-confident on the newest domain (\cref{fig:supp-collapse}). Among the 280 fits excluding the last \cddb stage, $\lambda_t$ is zero in $3\%$, $31\%$ and $98\%$ of the fits with $\tau_t<1.1$, $1.1\le\tau_t<1.3$ and $\tau_t\ge1.3$ (89, 52 and 139 fits).

On the last \cddb domain, accuracy on the 33 validation images is near the majority-class baseline of $52\%$ (observer $42\%$, modules $33$--$55\%$). The fitted $T_t$ reaches its grid limit ($50$), and $\tau_t$ reaches or approaches its limit ($16$--$20$); their ratio, $0.32$--$0.40$, determines the readout.

\begin{table*}[!t]
\centering
\caption{\textbf{The selectors' own class scores in the final decision} (\hide and Hash, test, mean $\pm$ std over 5 seeds, same images as the main tables). Own class scores: the selector's class marginal. Upper rows: weight one, no fitting. Lower rows: each evidence source and the modules use separate validation-fitted temperatures. $^\ast$\,Released, batch-dependent code. $^\S$\,Singled out after inspecting test results.}
\label{tab:supp-reuse}
\footnotesize
\setlength{\tabcolsep}{4pt}
\begin{tabular}{@{}l cc cc cc@{}}
\toprule
 & \multicolumn{2}{c}{\oh} & \multicolumn{2}{c}{\cddb} & \multicolumn{2}{c}{\dn} \\
\cmidrule(lr){2-3}\cmidrule(lr){4-5}\cmidrule(l){6-7}
 & AvgACC & Final & AvgACC & Final & AvgACC & Final \\
\midrule
\multicolumn{7}{@{}l}{\emph{HiDe-Prompt}} \\
own readout (as saved)$^\ast$ & 86.06{\scriptsize$\,\pm$\,0.38} & 88.56{\scriptsize$\,\pm$\,0.18} & 91.14{\scriptsize$\,\pm$\,0.34} & 86.39{\scriptsize$\,\pm$\,0.61} & 64.54{\scriptsize$\,\pm$\,0.08} & 64.51{\scriptsize$\,\pm$\,0.08} \\
own readout (per image) & 86.05{\scriptsize$\,\pm$\,0.32} & 88.51{\scriptsize$\,\pm$\,0.29} & 91.09{\scriptsize$\,\pm$\,0.31} & 86.15{\scriptsize$\,\pm$\,0.55} & 65.06{\scriptsize$\,\pm$\,0.08} & 65.99{\scriptsize$\,\pm$\,0.06} \\
own route, summed over heads ($B$) & 86.09{\scriptsize$\,\pm$\,0.31} & 88.58{\scriptsize$\,\pm$\,0.21} & 91.10{\scriptsize$\,\pm$\,0.35} & 86.19{\scriptsize$\,\pm$\,0.53} & 65.06{\scriptsize$\,\pm$\,0.08} & 66.00{\scriptsize$\,\pm$\,0.06} \\
own class scores alone & 84.80{\scriptsize$\,\pm$\,0.41} & 87.34{\scriptsize$\,\pm$\,0.35} & 92.16{\scriptsize$\,\pm$\,0.38} & 86.05{\scriptsize$\,\pm$\,0.76} & 64.53{\scriptsize$\,\pm$\,0.06} & 65.12{\scriptsize$\,\pm$\,0.04} \\
$B$ $\times$ own class scores & 86.61{\scriptsize$\,\pm$\,0.19} & 89.48{\scriptsize$\,\pm$\,0.14} & 93.08{\scriptsize$\,\pm$\,0.12} & 87.43{\scriptsize$\,\pm$\,0.27} & 67.38{\scriptsize$\,\pm$\,0.06} & 68.17{\scriptsize$\,\pm$\,0.06} \\
$B$ $\times$ observer evidence & 87.02{\scriptsize$\,\pm$\,0.27} & 89.46{\scriptsize$\,\pm$\,0.35} & 90.95{\scriptsize$\,\pm$\,0.21} & 86.52{\scriptsize$\,\pm$\,0.33} & 67.78{\scriptsize$\,\pm$\,0.05} & 68.59{\scriptsize$\,\pm$\,0.05} \\
\cmidrule{1-7}
$B$ $\times$ own class scores, calibrated & 86.64{\scriptsize$\,\pm$\,0.13} & 89.39{\scriptsize$\,\pm$\,0.15} & 93.07{\scriptsize$\,\pm$\,0.14} & 87.43{\scriptsize$\,\pm$\,0.20} & 67.38{\scriptsize$\,\pm$\,0.05} & 68.15{\scriptsize$\,\pm$\,0.05} \\
\method with the selector as observer & 86.66{\scriptsize$\,\pm$\,0.13} & 89.47{\scriptsize$\,\pm$\,0.23} & 93.08{\scriptsize$\,\pm$\,0.14} & 87.43{\scriptsize$\,\pm$\,0.19} & 67.53{\scriptsize$\,\pm$\,0.05} & 68.42{\scriptsize$\,\pm$\,0.08} \\
mixed by the observer $\times$ own class scores & 86.67{\scriptsize$\,\pm$\,0.16} & 89.53{\scriptsize$\,\pm$\,0.19} & 93.08{\scriptsize$\,\pm$\,0.12} & 87.48{\scriptsize$\,\pm$\,0.18} & 67.55{\scriptsize$\,\pm$\,0.05} & 68.49{\scriptsize$\,\pm$\,0.07} \\
mixed by the observer $\times$ both evidence sources$^\S$ & 87.16{\scriptsize$\,\pm$\,0.15} & 89.82{\scriptsize$\,\pm$\,0.31} & 92.88{\scriptsize$\,\pm$\,0.16} & 87.73{\scriptsize$\,\pm$\,0.56} & 68.34{\scriptsize$\,\pm$\,0.05} & 68.97{\scriptsize$\,\pm$\,0.05} \\
\rowcolor{carefill!55}\method & 86.98{\scriptsize$\,\pm$\,0.32} & 89.43{\scriptsize$\,\pm$\,0.25} & 90.90{\scriptsize$\,\pm$\,0.25} & 86.57{\scriptsize$\,\pm$\,0.44} & 67.68{\scriptsize$\,\pm$\,0.06} & 68.46{\scriptsize$\,\pm$\,0.07} \\
\midrule
\multicolumn{7}{@{}l}{\emph{Hash}} \\
own readout (as saved)$^\ast$ & 86.40{\scriptsize$\,\pm$\,0.24} & 89.07{\scriptsize$\,\pm$\,0.07} & 92.37{\scriptsize$\,\pm$\,0.36} & 87.75{\scriptsize$\,\pm$\,0.88} & 62.42{\scriptsize$\,\pm$\,0.61} & 58.89{\scriptsize$\,\pm$\,0.70} \\
own readout (per image) & 86.40{\scriptsize$\,\pm$\,0.24} & 89.07{\scriptsize$\,\pm$\,0.07} & 92.37{\scriptsize$\,\pm$\,0.36} & 87.75{\scriptsize$\,\pm$\,0.88} & 62.42{\scriptsize$\,\pm$\,0.61} & 58.89{\scriptsize$\,\pm$\,0.70} \\
own route, summed over heads ($B$) & 86.46{\scriptsize$\,\pm$\,0.26} & 89.13{\scriptsize$\,\pm$\,0.08} & 92.43{\scriptsize$\,\pm$\,0.32} & 87.80{\scriptsize$\,\pm$\,0.81} & 62.48{\scriptsize$\,\pm$\,0.60} & 58.98{\scriptsize$\,\pm$\,0.70} \\
own class scores alone & 85.10{\scriptsize$\,\pm$\,0.29} & 87.51{\scriptsize$\,\pm$\,0.30} & 92.70{\scriptsize$\,\pm$\,0.18} & 86.36{\scriptsize$\,\pm$\,0.35} & 64.89{\scriptsize$\,\pm$\,0.04} & 65.36{\scriptsize$\,\pm$\,0.04} \\
$B$ $\times$ own class scores & 86.92{\scriptsize$\,\pm$\,0.36} & 89.75{\scriptsize$\,\pm$\,0.39} & 93.84{\scriptsize$\,\pm$\,0.31} & 87.85{\scriptsize$\,\pm$\,0.50} & 67.68{\scriptsize$\,\pm$\,0.12} & 67.74{\scriptsize$\,\pm$\,0.18} \\
$B$ $\times$ observer evidence & 87.17{\scriptsize$\,\pm$\,0.21} & 89.41{\scriptsize$\,\pm$\,0.17} & 91.91{\scriptsize$\,\pm$\,0.22} & 87.39{\scriptsize$\,\pm$\,0.27} & 67.91{\scriptsize$\,\pm$\,0.09} & 68.25{\scriptsize$\,\pm$\,0.10} \\
\cmidrule{1-7}
$B$ $\times$ own class scores, calibrated & 86.90{\scriptsize$\,\pm$\,0.35} & 89.66{\scriptsize$\,\pm$\,0.36} & 94.04{\scriptsize$\,\pm$\,0.30} & 88.66{\scriptsize$\,\pm$\,0.86} & 67.68{\scriptsize$\,\pm$\,0.13} & 67.86{\scriptsize$\,\pm$\,0.16} \\
\method with the selector as observer & 86.91{\scriptsize$\,\pm$\,0.35} & 89.67{\scriptsize$\,\pm$\,0.35} & 94.10{\scriptsize$\,\pm$\,0.26} & 89.05{\scriptsize$\,\pm$\,0.71} & 67.72{\scriptsize$\,\pm$\,0.14} & 67.91{\scriptsize$\,\pm$\,0.17} \\
mixed by the observer $\times$ own class scores & 86.91{\scriptsize$\,\pm$\,0.37} & 89.70{\scriptsize$\,\pm$\,0.37} & 94.19{\scriptsize$\,\pm$\,0.27} & 89.41{\scriptsize$\,\pm$\,0.60} & 67.71{\scriptsize$\,\pm$\,0.14} & 67.89{\scriptsize$\,\pm$\,0.17} \\
mixed by the observer $\times$ both evidence sources$^\S$ & 87.24{\scriptsize$\,\pm$\,0.13} & 89.93{\scriptsize$\,\pm$\,0.23} & 93.76{\scriptsize$\,\pm$\,0.23} & 89.11{\scriptsize$\,\pm$\,0.64} & 68.78{\scriptsize$\,\pm$\,0.06} & 69.05{\scriptsize$\,\pm$\,0.08} \\
\rowcolor{carefill!55}\method & 87.24{\scriptsize$\,\pm$\,0.21} & 89.46{\scriptsize$\,\pm$\,0.19} & 92.03{\scriptsize$\,\pm$\,0.35} & 88.24{\scriptsize$\,\pm$\,0.78} & 67.73{\scriptsize$\,\pm$\,0.13} & 67.61{\scriptsize$\,\pm$\,0.13} \\
\bottomrule
\end{tabular}

\end{table*}
\section{The selectors' own class scores}
\label{sec:supp-reuse}
\begin{table}[t]
\centering
\caption{\textbf{Newest-domain validation performance}: accuracy and NLL averaged over stages and seeds for \method and the product of both evidence sources$^\S$ (\hide and Hash, fixed scalars). $^\S$\,Singled out after inspecting test results (\cref{tab:supp-reuse}).}
\label{tab:supp-valcheck}
\footnotesize
\setlength{\tabcolsep}{4pt}
\begin{tabular}{@{}ll cc cc@{}}
\toprule
 & & \multicolumn{2}{c}{accuracy (\%)} & \multicolumn{2}{c}{NLL} \\
\cmidrule(lr){3-4}\cmidrule(l){5-6}
Method & Data & \method & both & \method & both \\
\midrule
HiDe-Prompt & OH & 90.47 & 90.61 & 0.487 & 0.665 \\
 & CDDB & 78.63 & 80.93 & 0.384 & 0.376 \\
 & DN & 69.21 & 69.76 & 1.860 & 2.458 \\
\midrule
Hash & OH & 90.28 & 90.61 & 0.485 & 0.667 \\
 & CDDB & 79.29 & 81.39 & 0.363 & 0.355 \\
 & DN & 70.39 & 70.80 & 1.764 & 2.353 \\
\bottomrule
\end{tabular}

\end{table}
In the evaluated DIL checkpoints, the \hide and Hash selectors score every (domain, class) pair.
\Cref{tab:supp-reuse} fixes the selected route and sums its output over head domains for each class to obtain $B$, matching the method's own readout within $0.1$ points. It then multiplies this posterior by either the selector's class marginal or the observer's class evidence, with weight one and no fitting.
Although AvgACC improves as summarised in \cref{sec:exp-ablation}, final-accuracy gains from the selector's own scores are less consistent: for Hash, four of five seeds improve on \oh and two of five on \cddb.
The lower rows calibrate the selector's class marginal in the same way as the observer's, minimising its own NLL on newest-domain validation images over the observer's grid. The modules retain their separately fitted temperature and use one of three routing rules: the original selected route, a mixture weighted by the selector's domain marginal, or a mixture weighted by the observer.
The product of the observer's and selector's evidence, each at its own temperature, achieves the highest AvgACC in four of the six settings. On \cddb, combining the modules with only the selector's class scores performs better.
This product was singled out after inspecting the test results and is not part of \method.
Compared with \method, its AvgACC is higher in five settings and equal for Hash on \oh ($0.9$ points higher on average, $1.7$--$2.0$ on \cddb); its final accuracy is higher in all six ($0.8$ on average). It also exceeds the final accuracy obtained with the test-optimal weight on observer evidence alone, indicating that the selector scores add information absent from the observer.
On newest-domain validation images, this combination is also more accurate than \method in all six settings, but has higher NLL on \oh and \dn (\cref{tab:supp-valcheck}).

\begin{lrbox}{\suppcosttable}
\begin{minipage}{\columnwidth}
\captionsetup{type=table,hypcap=false}
\centering
\caption{\textbf{Inference time} at the last stage: the own readout's time in ms per image and the relative times of \methodlight (L) and \method (full).}
\label{tab:supp-cost}
\scriptsize
\setlength{\tabcolsep}{2.5pt}
\resizebox{\linewidth}{!}{\begin{tabular}{@{}l ccc ccc ccc@{}}
\toprule
 & \multicolumn{3}{c}{\oh} & \multicolumn{3}{c}{\cddb} & \multicolumn{3}{c}{\dn} \\
\cmidrule(lr){2-4}\cmidrule(lr){5-7}\cmidrule(l){8-10}
 & ms & L & full & ms & L & full & ms & L & full \\
\midrule
\sprompt & 1.79 & 1.02$\times$ & 2.51$\times$ & 1.82 & 1.00$\times$ & 2.95$\times$ & 1.84 & 1.00$\times$ & 3.42$\times$ \\
\soyo & 1.83 & 1.01$\times$ & 2.49$\times$ & 1.80 & 1.02$\times$ & 3.03$\times$ & 1.88 & 1.00$\times$ & 3.41$\times$ \\
\hide & 1.75 & 1.00$\times$ & 2.49$\times$ & 1.75 & 1.00$\times$ & 2.99$\times$ & 1.75 & 1.00$\times$ & 3.49$\times$ \\
Hash & 1.89 & 1.00$\times$ & 2.44$\times$ & 1.87 & 1.00$\times$ & 2.96$\times$ & 1.93 & 1.00$\times$ & 3.36$\times$ \\
\bottomrule
\end{tabular}
}
\end{minipage}
\end{lrbox}

\section{Cost}
\label{sec:supp-cost}
\begin{table}[!t]
\centering\usebox{\suppcosttable}
\end{table}
We time the last-stage checkpoint of seed 0 in each setting. \Cref{tab:supp-cost} reports the median of seven repeats using one RTX PRO 6000 GPU, single-precision floating point (FP32) and batch 128. All repeats use the same validation images (1,874, 1,537 and 3,072 on \oh, \cddb and \dn).
The own readout runs the selector's chosen module, requiring one query-encoder (prompt-free) pass and one prompted pass per image. Loading and fitting are excluded.
On one GPU, the observer step, including class statistics and 30 epochs of linear training on Gaussian samples, took $6$--$18$\,s per stage on \oh, at most $1.2$\,s on \cddb and $27$--$149$\,s on \dn. Fitting $T_t$ and $\tau_t$ requires one pass over newest-domain validation images.
Statistics for all learned (domain, class) pairs occupy 586\,MiB on \oh, 23\,MiB on \cddb and 4.6\,GiB on \dn. \hide and Hash already store such statistics for their selectors; this storage is additional for \sprompt, which stores $k$-means centres, and \soyo, which stores per-domain Gaussian mixtures.

\begin{table*}[!t]
\centering
\caption{\textbf{Cheaper class statistics} (\method, test; change from the full covariances in points, mean over 4 methods $\times$ 5 module seeds and 3 observer seeds; std over observer seeds at most $0.17$). MiB: stored statistics. Pooled: the domain's pooled covariance alone; ``$x$~+~pooled'': \cref{eq:shrink} with the class covariance replaced by its diagonal or by its top-$k$ eigen-directions, the remaining variance spread evenly.}
\label{tab:supp-storage}
\footnotesize
\setlength{\tabcolsep}{5pt}
\begin{tabular}{@{}l ccc ccc ccc@{}}
\toprule
 & \multicolumn{3}{c}{\oh} & \multicolumn{3}{c}{\cddb} & \multicolumn{3}{c}{\dn} \\
\cmidrule(lr){2-4}\cmidrule(lr){5-7}\cmidrule(l){8-10}
Class covariance & AvgACC & Final & MiB & AvgACC & Final & MiB & AvgACC & Final & MiB \\
\midrule
full covariance (main tables) & 0 & 0 & 586 & 0 & 0 & 22.5 & 0 & 0 & 4,661 \\
pooled covariance only & $-$0.09 & $-$0.09 & 9.8 & +0.02 & +0.04 & 11.3 & $-$1.03 & $-$1.34 & 19.6 \\
diagonal + pooled & $-$0.10 & $-$0.13 & 10.5 & $-$0.75 & $-$0.84 & 11.3 & $-$1.10 & $-$1.51 & 25.6 \\
rank 16 + pooled & +0.01 & +0.04 & 22.0 & $-$0.44 & $-$0.37 & 11.7 & $-$0.01 & $-$0.02 & 116.7 \\
rank 64 + pooled & 0.00 & 0.00 & 58.6 & $-$0.13 & $-$0.15 & 13.2 & $-$0.01 & $-$0.02 & 408.0 \\
full, stored in float16 & +0.02 & +0.07 & 292.9 & 0.00 & 0.00 & 11.3 & 0.00 & $-$0.01 & 2,330.7 \\
\bottomrule
\end{tabular}

\end{table*}

\paragraph{Cheaper statistics.}
We retrain the observer from cheaper class statistics (\cref{tab:supp-storage}). Temperatures were refitted on newest-domain validation images and fixed before testing, as in the main protocol. On \dn, keeping the top 16 eigen-directions of each class covariance, shrunk towards the pooled one, stores 117\,MiB instead of 4.6\,GiB and changes \method's mean AvgACC by $-0.01$ points; with 64 directions, the mean AvgACC change stays within $0.13$ points on every benchmark (58.6, 13.2 and 408\,MiB; worst setting $-0.25$, \sprompt on \cddb). On \cddb, rank 16 and diagonal + pooled lose $0.44$ and $0.75$. On \dn, the pooled-only and diagonal + pooled variants lose about one point, and the observer's domain accuracy falls from $84.3$ to $80.6$--$80.9\%$. Averaged over the four methods, \method's AvgACC stays above the own readouts with every variant.

\begin{table*}[!t]
\centering
\caption{\textbf{Observer-seed sensitivity} (\method, test, mean over 5 module seeds). own: the method's own readout; seed 0: the main-table observer; mean and range: five observers; matched: module seed $s$ paired with observer seed $s$ (mean $\pm$ std over five runs).}
\label{tab:supp-seeds}
\footnotesize
\setlength{\tabcolsep}{3.5pt}
\begin{tabular}{@{}ll c ccc c c ccc c@{}}
\toprule
 & & \multicolumn{5}{c}{AvgACC} & \multicolumn{5}{c}{Final} \\
\cmidrule(lr){3-7}\cmidrule(l){8-12}
Method & Data & own & seed 0 & mean & range & matched & own & seed 0 & mean & range & matched \\
\midrule
\sprompt & OH & 84.76 & 86.80 & 86.95 & 86.80--87.17 & 87.04{\scriptsize$\,\pm$\,0.47} & 87.29 & 89.37 & 89.50 & 89.37--89.63 & 89.58{\scriptsize$\,\pm$\,0.23} \\
 & CDDB & 90.23 & 91.87 & 91.91 & 91.80--92.05 & 91.96{\scriptsize$\,\pm$\,0.42} & 85.60 & 88.34 & 88.42 & 88.26--88.65 & 88.41{\scriptsize$\,\pm$\,0.93} \\
 & DN & 65.51 & 68.64 & 68.64 & 68.60--68.66 & 68.64{\scriptsize$\,\pm$\,0.04} & 65.81 & 69.29 & 69.29 & 69.27--69.30 & 69.30{\scriptsize$\,\pm$\,0.04} \\
\midrule
\soyo & OH & 82.95 & 87.22 & 87.29 & 87.19--87.42 & 87.35{\scriptsize$\,\pm$\,0.50} & 85.25 & 89.41 & 89.54 & 89.41--89.64 & 89.47{\scriptsize$\,\pm$\,0.17} \\
 & CDDB & 89.96 & 95.68 & 95.62 & 95.54--95.68 & 95.57{\scriptsize$\,\pm$\,0.24} & 79.24 & 90.01 & 89.88 & 89.69--90.19 & 89.79{\scriptsize$\,\pm$\,0.70} \\
 & DN & 69.33 & 71.55 & 71.54 & 71.52--71.56 & 71.55{\scriptsize$\,\pm$\,0.05} & 69.91 & 72.15 & 72.13 & 72.09--72.15 & 72.14{\scriptsize$\,\pm$\,0.07} \\
\midrule
\hide & OH & 86.05 & 86.98 & 87.05 & 86.82--87.39 & 87.02{\scriptsize$\,\pm$\,0.24} & 88.51 & 89.43 & 89.51 & 89.42--89.60 & 89.48{\scriptsize$\,\pm$\,0.07} \\
 & CDDB & 91.09 & 90.90 & 91.03 & 90.90--91.20 & 91.08{\scriptsize$\,\pm$\,0.22} & 86.15 & 86.57 & 86.57 & 86.48--86.62 & 86.50{\scriptsize$\,\pm$\,0.30} \\
 & DN & 65.06 & 67.68 & 67.69 & 67.65--67.73 & 67.69{\scriptsize$\,\pm$\,0.04} & 65.99 & 68.46 & 68.46 & 68.43--68.48 & 68.45{\scriptsize$\,\pm$\,0.08} \\
\midrule
Hash & OH & 86.40 & 87.24 & 87.25 & 87.08--87.54 & 87.35{\scriptsize$\,\pm$\,0.19} & 89.07 & 89.46 & 89.62 & 89.46--89.76 & 89.56{\scriptsize$\,\pm$\,0.25} \\
 & CDDB & 92.37 & 92.03 & 92.12 & 91.98--92.25 & 92.06{\scriptsize$\,\pm$\,0.43} & 87.75 & 88.24 & 88.21 & 88.15--88.29 & 88.33{\scriptsize$\,\pm$\,0.69} \\
 & DN & 62.42 & 67.73 & 67.73 & 67.71--67.74 & 67.72{\scriptsize$\,\pm$\,0.14} & 58.89 & 67.61 & 67.61 & 67.59--67.61 & 67.58{\scriptsize$\,\pm$\,0.15} \\
\bottomrule
\end{tabular}

\end{table*}

\begin{table*}[!t]
\centering
\caption{\textbf{Weight-only and joint temperature fits} (test, mean over 5 seeds). $\lambda_t$: the weight-only fit; joint: $(\lambda_t,u_t)$, the evidence weight and overall temperature fitted together on newest-domain validation images. One module: the observer-selected module replaces the mixture, as in \methodlight.}
\label{tab:supp-joint}
\footnotesize
\setlength{\tabcolsep}{4.5pt}
\begin{tabular}{@{}ll ccc ccc ccc@{}}
\toprule
 & & \multicolumn{3}{c}{AvgACC} & \multicolumn{3}{c}{Final} & \multicolumn{3}{c}{AvgACC, one module} \\
\cmidrule(lr){3-5}\cmidrule(lr){6-8}\cmidrule(l){9-11}
Method & Data & $\lambda_t$ & joint & \method & $\lambda_t$ & joint & \method & $\lambda_t$ & joint & \methodlight \\
\midrule
\sprompt & OH & 86.29 & 86.90 & 86.80 & 89.31 & 89.64 & 89.37 & 86.16 & 86.79 & 86.71 \\
 & CDDB & 92.01 & 91.89 & 91.87 & 87.35 & 87.35 & 88.34 & 91.83 & 91.76 & 91.77 \\
 & DN & 67.17 & 68.78 & 68.64 & 68.12 & 69.46 & 69.29 & 67.07 & 68.64 & 68.57 \\
\midrule
\soyo & OH & 86.59 & 87.29 & 87.22 & 89.36 & 89.41 & 89.41 & 86.33 & 87.08 & 87.09 \\
 & CDDB & 95.12 & 94.84 & 95.68 & 86.63 & 86.63 & 90.01 & 95.00 & 94.67 & 95.62 \\
 & DN & 70.23 & 71.95 & 71.55 & 71.26 & 72.64 & 72.15 & 70.12 & 71.79 & 71.44 \\
\midrule
\hide & OH & 86.37 & 87.00 & 86.98 & 88.72 & 89.47 & 89.43 & 86.31 & 86.98 & 86.94 \\
 & CDDB & 91.17 & 91.12 & 90.90 & 86.26 & 86.26 & 86.57 & 91.17 & 91.13 & 90.91 \\
 & DN & 65.09 & 67.59 & 67.68 & 66.06 & 68.34 & 68.46 & 65.05 & 67.58 & 67.63 \\
\midrule
Hash & OH & 86.74 & 87.29 & 87.24 & 89.23 & 89.71 & 89.46 & 86.74 & 87.30 & 87.23 \\
 & CDDB & 92.53 & 92.47 & 92.03 & 88.60 & 88.60 & 88.24 & 92.55 & 92.48 & 92.06 \\
 & DN & 62.47 & 66.84 & 67.73 & 58.96 & 65.89 & 67.61 & 62.45 & 66.88 & 67.71 \\
\bottomrule
\end{tabular}

\end{table*}

\section{The observer's seed}
\label{sec:supp-seeds}
For each benchmark, we trained five observers on the same statistics with seeds 0--4; seed 0 is used in the main tables.
We then refitted all temperatures for each observer on newest-domain validation images using the main protocol and recomputed test predictions for all sixty runs.
\Cref{tab:supp-seeds} reports \method with observer seed 0, the mean and range across observers, and a matched design pairing each module seed $s$ with observer seed $s$.
The largest standard deviations are $0.23$ points in AvgACC (\cref{sec:exp-cost}) and $0.22$ in final accuracy. Every observer improves AvgACC in at least ten settings; two of the five improve it in eleven.

\section{Fitting the weight with a temperature}
\label{sec:supp-joint}
The joint fit selects $(\lambda_t,u_t)$ for the score $(\log m_t+\lambda_t\log q_t(y\mid\bx))/u_t$ by minimising its NLL on newest-domain validation images. The search uses the weight-only grid for $\lambda_t$ and $301$ logarithmic values in $[10^{-2},10^{4}]$ for $u_t$; only $\lambda_t$ affects class predictions.
The temperature $u_t$ reaches its grid limit only at the last \cddb stage (37 of 40 fits), where neither source classifies the 33 validation images clearly above chance.
Compared with the weight-only fit ($u_t=1$), the joint fit gains $1.0$ points in AvgACC and $1.1$ in final accuracy on average (\cref{tab:supp-joint}); its AvgACC is $0.03$ below \method. \method leads by $0.4$ points in final accuracy: $1.1$ on \cddb, where the last-stage joint fit discards evidence while \method retains the ratio of two temperatures at or near their grid limits, and $0.3$ on \dn, mostly from Hash. On \oh, the joint fit is $0.1$ higher.

\begin{table*}[!t]
\centering
\caption{\textbf{Two-run ensembles and alternative combination rules} (test, mean over 5 seeds or 5 run pairs). Each block starts with the method's own readout; subsequent rows give changes from it in points. CaRe-L appears in \cref{tab:ablation} and \cref{tab:supp-ablation-final}.}
\label{tab:supp-controls}
\scriptsize
\setlength{\tabcolsep}{3.9pt}
\begin{tabular}{@{}l ccc ccc ccc ccc c@{}}
\toprule
 & \multicolumn{3}{c}{\sprompt} & \multicolumn{3}{c}{\soyo} & \multicolumn{3}{c}{\hide} & \multicolumn{3}{c}{Hash} & \\
\cmidrule(lr){2-4}\cmidrule(lr){5-7}\cmidrule(lr){8-10}\cmidrule(lr){11-13}
Readout & OH & CDDB & DN & OH & CDDB & DN & OH & CDDB & DN & OH & CDDB & DN & mean \\
\midrule
Own readout (AvgACC) & 84.76 & 90.23 & 65.51 & 82.95 & 89.96 & 69.33 & 86.05 & 91.09 & 65.06 & 86.40 & 92.37 & 62.42 & \\
\multicolumn{14}{@{}l}{\emph{Two runs of the method (seeds $s$ and $s{+}1$), two sets of trained modules, their class posteriors}} \\
\quad averaged & +1.51 & +0.98 & +0.99 & +2.32 & +0.22 & +1.53 & +0.65 & +0.21 & +0.85 & +0.56 & +0.57 & +1.16 & +0.96 \\
\quad multiplied & +1.34 & +0.98 & +0.96 & +2.37 & +0.22 & +1.60 & +0.72 & +0.21 & +0.93 & +0.56 & +0.57 & +1.22 & +0.97 \\
\multicolumn{14}{@{}l}{\emph{The two posteriors of \method at their temperatures, combined by}} \\
\rowcolor{carefill!55}\quad product (\method) & +2.04 & +1.64 & +3.13 & +4.28 & +5.72 & +2.22 & +0.93 & $-$0.19 & +2.62 & +0.84 & $-$0.34 & +5.31 & +2.35 \\
\quad average & +1.86 & +1.64 & +2.97 & +3.99 & +5.72 & +2.09 & +0.81 & $-$0.19 & +2.40 & +0.79 & $-$0.34 & +4.89 & +2.22 \\
\quad maximum (rule of LAE~\cite{gao2023lae}) & +1.77 & +1.64 & +2.56 & +3.79 & +5.72 & +1.70 & +0.77 & $-$0.19 & +1.96 & +0.65 & $-$0.34 & +4.37 & +2.03 \\
\quad entropy weights (rule of SAFE~\cite{zhao2024safe}) & +1.92 & +1.64 & +2.99 & +4.13 & +5.72 & +2.20 & +0.89 & $-$0.19 & +2.35 & +0.87 & $-$0.34 & +4.95 & +2.26 \\
\multicolumn{14}{@{}l}{\emph{The same, without temperatures}} \\
\quad product (weight one) & +1.82 & +1.51 & +2.11 & +4.28 & +5.69 & +0.25 & +0.95 & $-$0.14 & +2.56 & +0.78 & $-$0.46 & +5.45 & +2.07 \\
\quad average & +1.66 & +1.51 & +1.74 & +3.90 & +5.69 & $-$0.18 & +0.85 & $-$0.14 & +2.27 & +0.75 & $-$0.46 & +4.92 & +1.87 \\
\quad maximum & +1.51 & +1.51 & +1.53 & +3.79 & +5.69 & $-$0.40 & +0.78 & $-$0.14 & +2.14 & +0.62 & $-$0.46 & +4.78 & +1.78 \\
\quad entropy weights & +1.69 & +1.51 & +1.68 & +4.02 & +5.69 & $-$0.18 & +0.97 & $-$0.14 & +2.46 & +0.78 & $-$0.46 & +5.34 & +1.95 \\
\midrule
Own readout (final accuracy) & 87.29 & 85.60 & 65.81 & 85.25 & 79.24 & 69.91 & 88.51 & 86.15 & 65.99 & 89.07 & 87.75 & 58.89 & \\
\multicolumn{14}{@{}l}{\emph{Two runs of the method (seeds $s$ and $s{+}1$), two sets of trained modules, their class posteriors}} \\
\quad averaged & +1.55 & +1.40 & +1.20 & +2.02 & +0.18 & +1.39 & +0.82 & +0.13 & +0.91 & +0.41 & +0.98 & +1.46 & +1.04 \\
\quad multiplied & +1.47 & +1.40 & +1.12 & +2.13 & +0.18 & +1.45 & +0.97 & +0.13 & +1.05 & +0.48 & +0.98 & +1.32 & +1.06 \\
\multicolumn{14}{@{}l}{\emph{The two posteriors of \method at their temperatures, combined by}} \\
\rowcolor{carefill!55}\quad product (\method) & +2.08 & +2.74 & +3.48 & +4.16 & +10.77 & +2.25 & +0.92 & +0.41 & +2.46 & +0.39 & +0.48 & +8.73 & +3.24 \\
\quad average & +1.88 & +2.74 & +3.38 & +3.80 & +10.77 & +2.24 & +0.75 & +0.41 & +2.24 & +0.26 & +0.48 & +8.34 & +3.11 \\
\quad maximum (rule of LAE~\cite{gao2023lae}) & +1.61 & +2.74 & +2.97 & +3.54 & +10.77 & +1.85 & +0.49 & +0.41 & +1.73 & +0.11 & +0.48 & +7.76 & +2.87 \\
\quad entropy weights (rule of SAFE~\cite{zhao2024safe}) & +2.00 & +2.74 & +3.36 & +4.11 & +10.77 & +2.31 & +0.84 & +0.41 & +2.18 & +0.41 & +0.48 & +8.38 & +3.17 \\
\multicolumn{14}{@{}l}{\emph{The same, without temperatures}} \\
\quad product (weight one) & +1.65 & +2.56 & +2.19 & +3.83 & +10.57 & $-$0.32 & +0.92 & +0.40 & +2.38 & +0.31 & $-$0.26 & +9.32 & +2.80 \\
\quad average & +1.34 & +2.56 & +1.82 & +3.37 & +10.57 & $-$0.66 & +0.60 & +0.40 & +2.09 & +0.24 & $-$0.26 & +8.64 & +2.56 \\
\quad maximum & +1.07 & +2.56 & +1.63 & +3.20 & +10.57 & $-$0.88 & +0.47 & +0.40 & +1.97 & +0.13 & $-$0.26 & +8.52 & +2.45 \\
\quad entropy weights & +1.29 & +2.56 & +1.77 & +3.44 & +10.57 & $-$0.74 & +0.76 & +0.40 & +2.34 & +0.33 & $-$0.26 & +9.31 & +2.65 \\
\midrule
Own readout (AvgF, lower is better) & 1.06 & 1.12 & 1.47 & 0.49 & 0.18 & 1.36 & 1.37 & 1.44 & 1.60 & 1.01 & 1.46 & 11.98 & \\
\multicolumn{14}{@{}l}{\emph{Two runs of the method (seeds $s$ and $s{+}1$), two sets of trained modules, their class posteriors}} \\
\quad averaged & $-$0.39 & $-$0.19 & $-$0.21 & +0.06 & 0.00 & +0.01 & $-$0.34 & $-$0.28 & $-$0.27 & $-$0.02 & $-$0.18 & $-$1.08 & $-$0.24 \\
\quad multiplied & $-$0.40 & $-$0.19 & $-$0.18 & +0.07 & 0.00 & +0.02 & $-$0.47 & $-$0.28 & $-$0.39 & $-$0.15 & $-$0.18 & $-$0.87 & $-$0.25 \\
\multicolumn{14}{@{}l}{\emph{The two posteriors of \method at their temperatures, combined by}} \\
\rowcolor{carefill!55}\quad product (\method) & $-$0.10 & $-$0.72 & $-$0.73 & +0.61 & +0.37 & $-$0.29 & $-$0.33 & $-$0.58 & $-$0.51 & +0.33 & $-$0.77 & $-$8.56 & $-$0.94 \\
\quad average & $-$0.06 & $-$0.72 & $-$0.73 & +0.88 & +0.37 & $-$0.28 & $-$0.26 & $-$0.58 & $-$0.43 & +0.47 & $-$0.77 & $-$8.29 & $-$0.87 \\
\quad maximum (rule of LAE~\cite{gao2023lae}) & +0.20 & $-$0.72 & $-$0.72 & +1.05 & +0.37 & $-$0.25 & +0.04 & $-$0.58 & $-$0.34 & +0.57 & $-$0.77 & $-$8.07 & $-$0.77 \\
\quad entropy weights (rule of SAFE~\cite{zhao2024safe}) & $-$0.10 & $-$0.72 & $-$0.68 & +0.59 & +0.37 & $-$0.23 & $-$0.28 & $-$0.58 & $-$0.35 & +0.34 & $-$0.77 & $-$8.30 & $-$0.89 \\
\multicolumn{14}{@{}l}{\emph{The same, without temperatures}} \\
\quad product (weight one) & +0.09 & $-$0.50 & $-$0.53 & +1.19 & +0.68 & +0.23 & $-$0.31 & $-$0.43 & $-$0.81 & +0.37 & $-$0.52 & $-$9.96 & $-$0.87 \\
\quad average & +0.34 & $-$0.50 & $-$0.57 & +1.43 & +0.68 & +0.15 & $-$0.07 & $-$0.43 & $-$0.86 & +0.42 & $-$0.52 & $-$9.60 & $-$0.79 \\
\quad maximum & +0.55 & $-$0.50 & $-$0.61 & +1.55 & +0.68 & +0.14 & +0.04 & $-$0.43 & $-$0.88 & +0.42 & $-$0.52 & $-$9.65 & $-$0.77 \\
\quad entropy weights & +0.48 & $-$0.50 & $-$0.59 & +1.55 & +0.68 & +0.26 & $-$0.10 & $-$0.43 & $-$0.93 & +0.40 & $-$0.52 & $-$10.10 & $-$0.82 \\
\bottomrule
\end{tabular}

\end{table*}

\section{Two runs and other combination rules}
\label{sec:supp-controls}
Both controls in \cref{sec:exp-ablation} (\cref{tab:supp-controls}) use the same fixed scalars and test images without further fitting.
The first pairs each method's run $s$ with run $s{+}1$ (modulo five) and averages or multiplies their class posteriors. This uses twice as many trained modules. With the frozen QE feature shared, the ensemble uses one QE pass and two prompted passes per image.
Averaging the two runs outperforms \method in AvgACC for \hide and Hash on \cddb, where observer evidence does not help, and in final accuracy for Hash on \cddb and \oh ($0.41$ versus $0.39$). \methodlight gains more than this ensemble in ten settings in AvgACC and eleven in final accuracy (by less than $0.01$ for \hide and Hash on \oh). Replacing averaging with multiplication changes the ensemble gain by at most $0.2$ points.

The second replaces the product in \cref{eq:readout} with alternative rules on the same two tempered posteriors: their average, their elementwise maximum (LAE~\cite{gao2023lae}), or a sum of log-probabilities weighted per image by the softmax of negative entropies (SAFE~\cite{zhao2024safe}, $\gamma=1$).
Entropy weighting exceeds the product only for Hash on \oh in AvgACC ($0.03$ points), and for \soyo on \dn and Hash on \oh in final accuracy ($0.06$ and $0.02$). All four rules make identical decisions on the two-class \cddb.
Without temperatures, these rules fall up to $2.6$ points below \method in AvgACC (\soyo on \dn) and exceed it by more than $0.05$ points only for Hash on \dn, where the product and entropy weighting lead by $0.6$ points in final accuracy; the weight-one row of \cref{tab:ablation} gives the corresponding AvgACC result.

\begin{table*}[!t]
\centering
\caption{\textbf{Other methods in the same codebase} (mean $\pm$ std over 5 seeds where available). \method: \cref{tab:main}, on the same test images for \cddb and \dn; the \oh columns here include the 109 duplicate test images excluded there (\cref{sec:supp-implementation}). \hide uses its released, batch-dependent predictions (\cref{sec:supp-protocol}), rather than the per-image readout in \cref{tab:main}.}
\label{tab:supp-broad}
\footnotesize
\setlength{\tabcolsep}{6pt}
\begin{tabular}{@{}l cc cc cc@{}}
\toprule
 & \multicolumn{2}{c}{\oh} & \multicolumn{2}{c}{\cddb} & \multicolumn{2}{c}{\dn} \\
\cmidrule(lr){2-3}\cmidrule(lr){4-5}\cmidrule(l){6-7}
Method & AvgACC & Final & AvgACC & Final & AvgACC & Final \\
\midrule
\multicolumn{7}{@{}l}{\emph{One model for all domains, frozen backbone}} \\
CODA-Prompt~\cite{smith2023coda} & 84.46{\scriptsize$\,\pm$\,0.21} & 86.62{\scriptsize$\,\pm$\,0.23} & 87.04{\scriptsize$\,\pm$\,0.58} & 72.92{\scriptsize$\,\pm$\,2.33} & 54.55{\scriptsize$\,\pm$\,0.10} & 50.62{\scriptsize$\,\pm$\,0.14} \\
OS-Prompt~\cite{kim2024osprompt} & 84.22{\scriptsize$\,\pm$\,0.27} & 86.31{\scriptsize$\,\pm$\,0.51} & 86.49{\scriptsize$\,\pm$\,0.43} & 72.84{\scriptsize$\,\pm$\,2.14} & 52.60{\scriptsize$\,\pm$\,0.12} & 49.74{\scriptsize$\,\pm$\,0.19} \\
OS-Prompt++~\cite{kim2024osprompt} & 84.26{\scriptsize$\,\pm$\,0.31} & 86.33{\scriptsize$\,\pm$\,0.51} & 86.53{\scriptsize$\,\pm$\,0.39} & 72.69{\scriptsize$\,\pm$\,2.21} & 52.55{\scriptsize$\,\pm$\,0.07} & 49.74{\scriptsize$\,\pm$\,0.23} \\
CPS-Prompt~\cite{lim2026cps} & 83.96{\scriptsize$\,\pm$\,0.35} & 85.84{\scriptsize$\,\pm$\,0.42} & 85.75{\scriptsize$\,\pm$\,0.71} & 71.45{\scriptsize$\,\pm$\,1.47} & 53.64{\scriptsize$\,\pm$\,0.10} & 49.97{\scriptsize$\,\pm$\,0.14} \\
KA-Prompt~\cite{xu2025kaprompt} & 83.73{\scriptsize$\,\pm$\,0.47} & 85.90{\scriptsize$\,\pm$\,0.22} & 81.84{\scriptsize$\,\pm$\,0.33} & 74.96{\scriptsize$\,\pm$\,0.39} & 49.84{\scriptsize$\,\pm$\,0.03} & 50.60{\scriptsize$\,\pm$\,0.04} \\
\midrule
\multicolumn{7}{@{}l}{\emph{One model for all domains, backbone trained}} \\
DUCT~\cite{zhou2025duct} & 86.71{\scriptsize$\,\pm$\,0.11} & 88.87{\scriptsize$\,\pm$\,0.33} & 81.65{\scriptsize$\,\pm$\,2.55} & 67.58{\scriptsize$\,\pm$\,3.86} & 63.58{\scriptsize$\,\pm$\,0.06} & 59.96{\scriptsize$\,\pm$\,0.12} \\
SLCA~\cite{zhang2023slca} & 88.16{\scriptsize$\,\pm$\,0.41} & 90.14{\scriptsize$\,\pm$\,0.46} & 95.52{\scriptsize$\,\pm$\,0.22} & 89.35{\scriptsize$\,\pm$\,1.37} & 68.71{\scriptsize$\,\pm$\,0.05} & 67.97{\scriptsize$\,\pm$\,0.07} \\
\midrule
\multicolumn{7}{@{}l}{\emph{Prompt-free features only (one run)}} \\
\ranpac-style head~\cite{mcdonnell2023ranpac} & 87.49 & 89.42 & 88.19 & 78.34 & 64.80 & 63.20 \\
Observer alone (ours) & 85.79 & 87.22 & 89.26 & 86.37 & 66.05 & 66.69 \\
\midrule
\multicolumn{7}{@{}l}{\emph{One module per domain, own readout}} \\
S-Prompt~\cite{wang2022sprompt} & 84.71{\scriptsize$\,\pm$\,0.37} & 86.99{\scriptsize$\,\pm$\,0.40} & 90.23{\scriptsize$\,\pm$\,0.81} & 85.60{\scriptsize$\,\pm$\,1.92} & 65.51{\scriptsize$\,\pm$\,0.10} & 65.81{\scriptsize$\,\pm$\,0.03} \\
SOYO~\cite{wang2025soyo} & 82.91{\scriptsize$\,\pm$\,0.85} & 85.05{\scriptsize$\,\pm$\,0.60} & 89.96{\scriptsize$\,\pm$\,0.49} & 79.24{\scriptsize$\,\pm$\,0.95} & 69.33{\scriptsize$\,\pm$\,0.08} & 69.91{\scriptsize$\,\pm$\,0.08} \\
HiDe-Prompt~\cite{wang2023hide} & 85.92{\scriptsize$\,\pm$\,0.36} & 88.12{\scriptsize$\,\pm$\,0.21} & 91.14{\scriptsize$\,\pm$\,0.34} & 86.39{\scriptsize$\,\pm$\,0.61} & 64.54{\scriptsize$\,\pm$\,0.08} & 64.51{\scriptsize$\,\pm$\,0.08} \\
Hash~\cite{li2026hash} & 86.31{\scriptsize$\,\pm$\,0.20} & 88.64{\scriptsize$\,\pm$\,0.12} & 92.37{\scriptsize$\,\pm$\,0.36} & 87.75{\scriptsize$\,\pm$\,0.88} & 62.42{\scriptsize$\,\pm$\,0.61} & 58.89{\scriptsize$\,\pm$\,0.70} \\
\bottomrule
\end{tabular}

\end{table*}

\section{Other methods in the same codebase}
\label{sec:supp-broad}

\Cref{tab:supp-broad} reports other methods trained in the same codebase.
The \ranpac-style head applies random projection and ridge regression to prompt-free features without first-stage adaptation.

\begin{table*}[!t]
\centering
\caption{\textbf{All readouts on trained \core sessions} (test images of these sessions, mean $\pm$ std over 5 seeds). The row order follows \cref{tab:supp-full-OH}; saved batch predictions, the summed route and the selection policy are excluded because they lie outside the \core protocol.}
\label{tab:supp-core50-full}
\tiny
\setlength{\tabcolsep}{1.6pt}
\resizebox{\textwidth}{!}{\begin{tabular}{@{}l ccc ccc ccc ccc@{}}
\toprule
 & \multicolumn{3}{c}{\sprompt} & \multicolumn{3}{c}{\soyo} & \multicolumn{3}{c}{\hide} & \multicolumn{3}{c}{Hash} \\
\cmidrule(lr){2-4}\cmidrule(lr){5-7}\cmidrule(lr){8-10}\cmidrule(l){11-13}
Readout & AvgACC & Final & AvgF & AvgACC & Final & AvgF & AvgACC & Final & AvgF & AvgACC & Final & AvgF \\
\midrule
own readout (per image) & 96.31{\tiny$\pm$0.18} & 96.29{\tiny$\pm$0.30} & 0.05{\tiny$\pm$0.06} & 97.61{\tiny$\pm$0.23} & 97.52{\tiny$\pm$0.25} & 0.00{\tiny$\pm$0.00} & 97.28{\tiny$\pm$0.13} & 97.60{\tiny$\pm$0.21} & 0.57{\tiny$\pm$0.03} & 97.23{\tiny$\pm$0.06} & 97.67{\tiny$\pm$0.13} & 0.58{\tiny$\pm$0.14} \\
observer alone & 95.01{\tiny$\pm$0.00} & 95.17{\tiny$\pm$0.00} & 0.81{\tiny$\pm$0.00} & 95.01{\tiny$\pm$0.00} & 95.17{\tiny$\pm$0.00} & 0.81{\tiny$\pm$0.00} & 95.01{\tiny$\pm$0.00} & 95.17{\tiny$\pm$0.00} & 0.81{\tiny$\pm$0.00} & 95.01{\tiny$\pm$0.00} & 95.17{\tiny$\pm$0.00} & 0.81{\tiny$\pm$0.00} \\
observer selects, no evidence & 96.46{\tiny$\pm$0.16} & 96.53{\tiny$\pm$0.21} & 0.16{\tiny$\pm$0.04} & 97.63{\tiny$\pm$0.22} & 97.57{\tiny$\pm$0.24} & 0.15{\tiny$\pm$0.08} & 97.28{\tiny$\pm$0.12} & 97.60{\tiny$\pm$0.19} & 0.57{\tiny$\pm$0.05} & 97.23{\tiny$\pm$0.07} & 97.70{\tiny$\pm$0.14} & 0.54{\tiny$\pm$0.16} \\
all mixed, no evidence & 96.47{\tiny$\pm$0.16} & 96.55{\tiny$\pm$0.21} & 0.18{\tiny$\pm$0.04} & 97.64{\tiny$\pm$0.22} & 97.59{\tiny$\pm$0.24} & 0.12{\tiny$\pm$0.05} & 97.28{\tiny$\pm$0.12} & 97.61{\tiny$\pm$0.18} & 0.56{\tiny$\pm$0.06} & 97.23{\tiny$\pm$0.07} & 97.70{\tiny$\pm$0.14} & 0.54{\tiny$\pm$0.16} \\
observer selects, weight one & 96.21{\tiny$\pm$0.06} & 96.13{\tiny$\pm$0.13} & 0.59{\tiny$\pm$0.17} & 97.03{\tiny$\pm$0.11} & 96.91{\tiny$\pm$0.13} & 0.79{\tiny$\pm$0.15} & 96.91{\tiny$\pm$0.07} & 97.38{\tiny$\pm$0.10} & 0.43{\tiny$\pm$0.12} & 96.89{\tiny$\pm$0.08} & 97.53{\tiny$\pm$0.12} & 0.31{\tiny$\pm$0.10} \\
all mixed, weight one & 96.21{\tiny$\pm$0.06} & 96.14{\tiny$\pm$0.14} & 0.58{\tiny$\pm$0.17} & 97.03{\tiny$\pm$0.11} & 96.92{\tiny$\pm$0.14} & 0.78{\tiny$\pm$0.15} & 96.91{\tiny$\pm$0.07} & 97.38{\tiny$\pm$0.10} & 0.43{\tiny$\pm$0.12} & 96.89{\tiny$\pm$0.08} & 97.53{\tiny$\pm$0.12} & 0.31{\tiny$\pm$0.10} \\
observer selects, weight fitted alone & 96.54{\tiny$\pm$0.13} & 96.47{\tiny$\pm$0.17} & 0.74{\tiny$\pm$0.17} & 97.61{\tiny$\pm$0.15} & 97.31{\tiny$\pm$0.27} & 0.88{\tiny$\pm$0.26} & 97.31{\tiny$\pm$0.11} & 97.60{\tiny$\pm$0.06} & 0.56{\tiny$\pm$0.19} & 97.24{\tiny$\pm$0.05} & 97.68{\tiny$\pm$0.13} & 0.48{\tiny$\pm$0.17} \\
all mixed, weight fitted alone & 96.55{\tiny$\pm$0.13} & 96.50{\tiny$\pm$0.17} & 0.72{\tiny$\pm$0.15} & 97.61{\tiny$\pm$0.14} & 97.32{\tiny$\pm$0.24} & 0.86{\tiny$\pm$0.23} & 97.31{\tiny$\pm$0.10} & 97.61{\tiny$\pm$0.07} & 0.55{\tiny$\pm$0.20} & 97.24{\tiny$\pm$0.05} & 97.69{\tiny$\pm$0.14} & 0.47{\tiny$\pm$0.18} \\
\rowcolor{carefill!55}\methodlight & 96.45{\tiny$\pm$0.09} & 96.58{\tiny$\pm$0.19} & 0.39{\tiny$\pm$0.14} & 97.42{\tiny$\pm$0.16} & 97.58{\tiny$\pm$0.35} & 0.47{\tiny$\pm$0.24} & 96.89{\tiny$\pm$0.10} & 97.44{\tiny$\pm$0.10} & 0.39{\tiny$\pm$0.11} & 96.92{\tiny$\pm$0.09} & 97.64{\tiny$\pm$0.09} & 0.28{\tiny$\pm$0.10} \\
\rowcolor{carefill!55}\method & 96.45{\tiny$\pm$0.09} & 96.62{\tiny$\pm$0.22} & 0.34{\tiny$\pm$0.16} & 97.42{\tiny$\pm$0.17} & 97.57{\tiny$\pm$0.33} & 0.48{\tiny$\pm$0.24} & 96.89{\tiny$\pm$0.10} & 97.44{\tiny$\pm$0.10} & 0.39{\tiny$\pm$0.11} & 96.92{\tiny$\pm$0.09} & 97.64{\tiny$\pm$0.09} & 0.28{\tiny$\pm$0.10} \\
\bottomrule
\end{tabular}
}
\end{table*}
\section{The held-out benchmark \core}
\label{sec:supp-core50}
\begin{table*}[t]
\centering
\caption{\textbf{The three unseen \core sessions} (s3, s7, s10; mean $\pm$ std over 5 seeds). AvgACC averages unseen-session accuracy over eight stages; Final is accuracy after the last stage. These sessions are never used for training. Rows as in \cref{tab:supp-core50-full}.}
\label{tab:supp-core50-unseen}
\tiny
\setlength{\tabcolsep}{2.4pt}
\resizebox{\textwidth}{!}{\begin{tabular}{@{}l cc cc cc cc@{}}
\toprule
 & \multicolumn{2}{c}{\sprompt} & \multicolumn{2}{c}{\soyo} & \multicolumn{2}{c}{\hide} & \multicolumn{2}{c}{Hash} \\
\cmidrule(lr){2-3}\cmidrule(lr){4-5}\cmidrule(lr){6-7}\cmidrule(l){8-9}
Readout & AvgACC & Final & AvgACC & Final & AvgACC & Final & AvgACC & Final \\
\midrule
own readout (per image) & 81.47{\tiny$\pm$0.39} & 83.00{\tiny$\pm$0.33} & 82.67{\tiny$\pm$0.62} & 83.31{\tiny$\pm$0.83} & 86.65{\tiny$\pm$0.27} & 88.32{\tiny$\pm$0.59} & 86.61{\tiny$\pm$0.14} & 89.72{\tiny$\pm$0.33} \\
observer alone & 83.33{\tiny$\pm$0.00} & 86.77{\tiny$\pm$0.00} & 83.33{\tiny$\pm$0.00} & 86.77{\tiny$\pm$0.00} & 83.33{\tiny$\pm$0.00} & 86.77{\tiny$\pm$0.00} & 83.33{\tiny$\pm$0.00} & 86.77{\tiny$\pm$0.00} \\
observer selects, no evidence & 84.74{\tiny$\pm$0.55} & 87.07{\tiny$\pm$0.52} & 84.37{\tiny$\pm$0.48} & 85.56{\tiny$\pm$0.45} & 87.08{\tiny$\pm$0.28} & 88.82{\tiny$\pm$0.43} & 86.90{\tiny$\pm$0.13} & 89.96{\tiny$\pm$0.32} \\
all mixed, no evidence & 85.74{\tiny$\pm$0.55} & 88.00{\tiny$\pm$0.52} & 85.52{\tiny$\pm$0.46} & 86.73{\tiny$\pm$0.51} & 87.09{\tiny$\pm$0.27} & 88.86{\tiny$\pm$0.38} & 86.91{\tiny$\pm$0.13} & 89.96{\tiny$\pm$0.34} \\
observer selects, weight one & 85.75{\tiny$\pm$0.20} & 88.35{\tiny$\pm$0.09} & 87.76{\tiny$\pm$0.18} & 89.41{\tiny$\pm$0.20} & 87.46{\tiny$\pm$0.18} & 90.28{\tiny$\pm$0.22} & 87.35{\tiny$\pm$0.08} & 90.61{\tiny$\pm$0.26} \\
all mixed, weight one & 86.09{\tiny$\pm$0.18} & 88.55{\tiny$\pm$0.11} & 88.07{\tiny$\pm$0.20} & 89.67{\tiny$\pm$0.15} & 87.48{\tiny$\pm$0.18} & 90.30{\tiny$\pm$0.22} & 87.36{\tiny$\pm$0.08} & 90.60{\tiny$\pm$0.29} \\
observer selects, weight fitted alone & 86.07{\tiny$\pm$0.31} & 88.77{\tiny$\pm$0.18} & 87.30{\tiny$\pm$0.28} & 89.79{\tiny$\pm$0.36} & 87.43{\tiny$\pm$0.22} & 90.27{\tiny$\pm$0.21} & 87.22{\tiny$\pm$0.14} & 90.75{\tiny$\pm$0.29} \\
all mixed, weight fitted alone & 86.79{\tiny$\pm$0.33} & 89.17{\tiny$\pm$0.21} & 88.24{\tiny$\pm$0.30} & 90.26{\tiny$\pm$0.39} & 87.45{\tiny$\pm$0.22} & 90.30{\tiny$\pm$0.21} & 87.24{\tiny$\pm$0.14} & 90.77{\tiny$\pm$0.28} \\
\rowcolor{carefill!55}\methodlight & 86.18{\tiny$\pm$0.29} & 88.82{\tiny$\pm$0.29} & 87.99{\tiny$\pm$0.22} & 89.26{\tiny$\pm$1.18} & 87.51{\tiny$\pm$0.16} & 90.32{\tiny$\pm$0.19} & 87.40{\tiny$\pm$0.09} & 90.52{\tiny$\pm$0.35} \\
\rowcolor{carefill!55}\method & 86.71{\tiny$\pm$0.28} & 89.30{\tiny$\pm$0.27} & 88.64{\tiny$\pm$0.22} & 90.01{\tiny$\pm$0.93} & 87.52{\tiny$\pm$0.17} & 90.34{\tiny$\pm$0.21} & 87.42{\tiny$\pm$0.09} & 90.54{\tiny$\pm$0.37} \\
\bottomrule
\end{tabular}
}
\end{table*}
\begin{table*}[t]
\centering
\caption{\textbf{\core: scalars fitted on newest-domain validation images} at each stage, averaged over 5 seeds (as in \cref{tab:supp-scalars}). S-P: \sprompt; HiDe: \hide.}
\label{tab:supp-core50-scalars}
\scriptsize
\setlength{\tabcolsep}{3pt}
\begin{tabular}{@{}l cc cccc cccc cccc@{}}
\toprule
 & & & \multicolumn{4}{c}{$\tau_t$ (\method)} & \multicolumn{4}{c}{$w_t=\tau_t/T_t$} & \multicolumn{4}{c}{$\lambda_t$ (fitted alone)} \\
\cmidrule(lr){4-7}\cmidrule(lr){8-11}\cmidrule(l){12-15}
$t$ & $|\mathcal{V}_t|$ & $T_t$ & S-P & SOYO & HiDe & Hash & S-P & SOYO & HiDe & Hash & S-P & SOYO & HiDe & Hash \\
\midrule
1 & 300 & 1.15 & 0.72 & 0.72 & 0.70 & 0.76 & 0.62 & 0.62 & 0.61 & 0.66 & 0.19 & 0.27 & 0.12 & 0.13 \\
2 & 300 & 1.35 & 0.82 & 0.91 & 1.31 & 1.27 & 0.61 & 0.67 & 0.97 & 0.94 & 0.13 & 0.06 & 0.00 & 0.00 \\
3 & 300 & 1.02 & 0.56 & 0.45 & 1.08 & 1.04 & 0.55 & 0.44 & 1.05 & 1.01 & 0.46 & 0.50 & 0.24 & 0.14 \\
4 & 300 & 1.38 & 0.91 & 0.67 & 1.54 & 1.66 & 0.66 & 0.48 & 1.11 & 1.20 & 0.13 & 0.21 & 0.00 & 0.00 \\
5 & 300 & 1.38 & 0.69 & 0.80 & 1.38 & 1.28 & 0.50 & 0.58 & 1.00 & 0.92 & 0.23 & 0.24 & 0.00 & 0.00 \\
6 & 300 & 1.74 & 0.84 & 0.99 & 1.95 & 1.99 & 0.48 & 0.57 & 1.12 & 1.14 & 0.08 & 0.05 & 0.00 & 0.00 \\
7 & 300 & 1.23 & 0.53 & 0.48 & 1.19 & 1.08 & 0.43 & 0.39 & 0.96 & 0.87 & 0.34 & 0.31 & 0.15 & 0.15 \\
8 & 300 & 1.10 & 0.37 & 0.38 & 1.03 & 0.45 & 0.34 & 0.35 & 0.94 & 0.41 & 0.52 & 0.61 & 0.63 & 0.51 \\
\bottomrule
\end{tabular}

\end{table*}

\begin{table*}[!t]
\centering\begin{minipage}{0.58\textwidth}
\centering
\caption{\textbf{\core results for every seed} (test): trained-session results and last-stage unseen-session results.}
\label{tab:supp-core50-seeds}
\scriptsize
\setlength{\tabcolsep}{2.6pt}
\resizebox{\linewidth}{!}{\begin{tabular}{@{}ll ccc ccc ccc@{}}
\toprule
 & & \multicolumn{3}{c}{Own readout} & \multicolumn{3}{c}{+ \methodlight} & \multicolumn{3}{c}{+ \method}\\
\cmidrule(lr){3-5}\cmidrule(lr){6-8}\cmidrule(l){9-11}
Method & Seed & AvgACC & Final & unseen & AvgACC & Final & unseen & AvgACC & Final & unseen\\
\midrule
\sprompt & 0 & 96.23 & 96.38 & 82.61 & 96.36 & 96.33 & 88.58 & 96.35 & 96.33 & 89.08\\
 & 1 & 96.31 & 96.38 & 82.70 & 96.45 & 96.75 & 88.47 & 96.45 & 96.79 & 88.98\\
 & 2 & 96.20 & 96.00 & 83.37 & 96.39 & 96.58 & 89.07 & 96.39 & 96.62 & 89.38\\
 & 3 & 96.61 & 96.71 & 83.06 & 96.58 & 96.79 & 89.09 & 96.59 & 96.88 & 89.63\\
 & 4 & 96.19 & 96.00 & 83.26 & 96.48 & 96.46 & 88.91 & 96.48 & 96.50 & 89.41\\
\midrule
\soyo & 0 & 97.80 & 97.75 & 82.81 & 97.52 & 97.67 & 89.99 & 97.52 & 97.71 & 90.62\\
 & 1 & 97.29 & 97.38 & 83.82 & 97.21 & 97.17 & 90.09 & 97.21 & 97.21 & 90.49\\
 & 2 & 97.83 & 97.75 & 84.37 & 97.61 & 97.92 & 87.21 & 97.63 & 97.88 & 88.39\\
 & 3 & 97.62 & 97.54 & 83.33 & 97.47 & 97.88 & 89.66 & 97.46 & 97.83 & 90.48\\
 & 4 & 97.49 & 97.17 & 82.23 & 97.31 & 97.25 & 89.38 & 97.30 & 97.21 & 90.08\\
\midrule
\hide & 0 & 97.36 & 97.62 & 88.99 & 96.99 & 97.42 & 90.50 & 96.99 & 97.42 & 90.50\\
 & 1 & 97.14 & 97.46 & 87.74 & 96.99 & 97.54 & 90.01 & 96.99 & 97.54 & 89.99\\
 & 2 & 97.18 & 97.96 & 88.73 & 96.87 & 97.33 & 90.36 & 96.87 & 97.33 & 90.34\\
 & 3 & 97.46 & 97.50 & 87.67 & 96.79 & 97.54 & 90.30 & 96.80 & 97.54 & 90.32\\
 & 4 & 97.25 & 97.46 & 88.46 & 96.81 & 97.38 & 90.46 & 96.81 & 97.38 & 90.52\\
\midrule
Hash & 0 & 97.18 & 97.79 & 90.08 & 96.88 & 97.58 & 90.94 & 96.89 & 97.58 & 90.97\\
 & 1 & 97.20 & 97.71 & 89.60 & 96.98 & 97.71 & 90.29 & 96.98 & 97.71 & 90.29\\
 & 2 & 97.17 & 97.46 & 89.80 & 96.77 & 97.54 & 90.23 & 96.77 & 97.54 & 90.20\\
 & 3 & 97.25 & 97.75 & 89.22 & 96.97 & 97.62 & 90.28 & 96.97 & 97.62 & 90.31\\
 & 4 & 97.33 & 97.62 & 89.90 & 96.98 & 97.75 & 90.88 & 96.98 & 97.75 & 90.91\\
\bottomrule
\end{tabular}
}
\end{minipage}\end{table*}

\paragraph{Protocol.}
\core was not used to develop \method. Its data splits, code, grids, readouts and metrics were fixed before the first full training run, and all validation fits were fixed before any test prediction (\cref{sec:supp-protocol}). \Cref{tab:core50} reports the standard unseen test sessions (s3, s7, s10), which are never used for training. This evaluation was planned for the supplement; after the results were inspected, it replaced the trained-session comparison planned for \cref{tab:core50}. That comparison, including \methodlight, is reported in \cref{tab:supp-core50-full,tab:supp-core50-seeds}; \cref{sec:exp-heldout} gives the range of \method's five-seed mean accuracy changes on trained sessions.

\paragraph{Data.}
\core contains 50 household objects from ten categories, each held and rotated before an eye-level camera. Its eleven sessions (eight indoor, three outdoor) vary in background and lighting and contain 300 frames per object per session.
Using the $128\times128$ images, we treat the standard training sessions (s1, s2, s4, s5, s6, s8, s9, s11) as eight sequential domains in that order. Labels identify objects (50 classes).
We retain every fifth frame and divide each session--object sequence into ten contiguous temporal blocks. A seeded permutation assigns one block to validation, one to test and eight to training, keeping validation and test video segments outside training.
Each stage contains 2,400 training images (2,399 for s2 and s5), 300 validation images and 300 test images.
No validation, test or unseen image is pixel-identical to an earlier image, so none is removed.
The standard test sessions (s3, s7, s10; 9,000 images at the same stride) remain unseen during training. Every readout is evaluated on them after each stage (\cref{tab:supp-core50-unseen}).

\paragraph{Training and readout.}
The four methods use five seeds and the same codebase (its extension for \hide), backbone and stage budget as the other three benchmarks (batch 128, 15 epochs). \sprompt and \soyo use their released \core setting, with one 50-class head per domain.
The observer, shared across runs, and all temperature and weight-only fits follow \cref{sec:supp-protocol} exactly.

\paragraph{Results.}
On trained sessions, last-stage accuracy is $96.3$--$97.7\%$ for the methods' own readouts and $95.2\%$ for the observer alone (\cref{tab:supp-core50-full}). \method changes five-seed mean final accuracy by $-0.16$ to $+0.33$ points, AvgACC by $-0.39$ to $+0.14$, and AvgF by at most $0.5$.
AvgACC decreases with \method in every seed for \soyo, \hide and Hash (\cref{tab:supp-core50-seeds}).
The gap between \methodlight and \method is at most $0.04$ points in mean AvgACC and final accuracy. The observer identifies the session of $99.4$--$100\%$ of test images at every stage, so the mixture effectively uses only the correct module.
On unseen sessions (\cref{tab:supp-core50-unseen}), the methods' own readouts reach $83.0$--$89.7\%$ last-stage accuracy, versus $86.8\%$ for the observer alone. \method improves on each method's own readout by $6.3$ and $6.7$ points for \sprompt and \soyo, and $2.0$ and $0.8$ for \hide and Hash, with gains in every seed (\cref{tab:supp-core50-seeds}). Stage-averaged gains are $0.8$--$6.0$ points.
The weight-only fit exceeds \method's trained-session AvgACC for all four methods (by $0.10$--$0.42$ points) and its final accuracy for \hide and Hash ($0.17$ and $0.05$). Its unseen-session final accuracy is within $0.26$ points of \method.
Of the 160 fits of $\tau_t$, 4 reach the lower grid limit (\cref{tab:supp-core50-scalars}). The weight-only fit is zero in 21 and 20 of the 40 fits for \hide and Hash, respectively, and never for \sprompt or \soyo.
\clearpage
\begin{table*}[t]
\centering
\caption{\textbf{Data splits} (image counts; domains in stage order), shared across all methods and seeds. \oh counts are before duplicate removal (\cref{sec:supp-implementation}).}
\label{tab:supp-splits}
\scriptsize
\setlength{\tabcolsep}{5pt}
\begin{minipage}{\columnwidth}
\begin{tabular*}{\linewidth}{@{\extracolsep{\fill}}lrrr@{}}
\toprule
Domain & Train & Val & Test \\
\midrule
\multicolumn{4}{@{}l@{}}{\makebox[0pt][l]{\emph{\oh: 70/15/15\% per class in each domain}}} \\
Art        &  1,677 &   338 &   412 \\
Clipart    &  3,035 &   624 &   706 \\
Product    &  3,078 &   635 &   726 \\
Real World &  3,022 &   621 &   714 \\
Total      & 10,812 & 2,218 & 2,558 \\
\midrule
\multicolumn{4}{@{}l@{}}{\makebox[0pt][l]{\emph{\cddb: official training and held-out images pooled, split 8:1:1}}} \\
GauGAN          &  6,400 &   800 &   800 \\
BigGAN          &  2,560 &   320 &   320 \\
WildDeepfake    &  6,617 &   827 &   827 \\
WhichFaceIsReal &  1,280 &   160 &   160 \\
SAN             &    265 &    33 &    33 \\
Total           & 17,122 & 2,140 & 2,140 \\
\midrule
\multicolumn{4}{@{}l@{}}{\makebox[0pt][l]{\emph{\dn: official test split; 10\% of official training split for validation}}} \\
clipart   &  30,168 &  3,357 &  14,604 \\
infograph &  32,422 &  3,601 &  15,582 \\
painting  &  45,374 &  5,042 &  21,850 \\
quickdraw & 108,675 & 12,075 &  51,750 \\
real      & 108,823 & 12,083 &  52,041 \\
sketch    &  43,395 &  4,817 &  20,916 \\
Total     & 368,857 & 40,975 & 176,743 \\
\bottomrule
\end{tabular*}

\end{minipage}
\end{table*}
\begin{table*}[t]
\centering
\caption{\textbf{Training settings in our runs.} Every stage uses batches of 128 images and 15 epochs. For prompt methods, the optimiser and initial learning rate (LR) apply to all training phases. For DUCT and SLCA, initial LR is given as backbone / classifier. $^{\dagger}$\,Classifier averaging starts after one warm-up epoch. $^{\ddagger}$\,Optimal transport uses a numerically stable solver. Pool: prompt-pool size.}
\label{tab:supp-settings}
\scriptsize
\setlength{\tabcolsep}{4pt}
\begin{tabular}{@{}lllllccl@{}}
\toprule
Method & Optimiser & Initial LR & Schedule & Weight decay & Prompt length & Pool & Auxiliary phases (epochs) \\
\midrule
\sprompt & Adam & $10^{-3}$ & cosine & $2{\times}10^{-4}$ & 8 & -- & -- \\
\soyo    & Adam & $10^{-3}$ & cosine & $2{\times}10^{-4}$ & 8 & -- & selector (30) \\
\hide    & Adam & $10^{-3}$ & cosine & 0 & 8 & -- & selector (20), selector alignment (30), classifier alignment (30) \\
Hash     & Adam & $10^{-3}$ & cosine & 0 & 8 & 100 & selector (50), selector alignment (30), classifier alignment (30) \\
\midrule
CODA-Prompt & Adam & $10^{-3}$ & cosine & 0 & 8 & 100 & -- \\
OS-Prompt, OS-Prompt++ & Adam & $10^{-3}$ & cosine & 0 & 8 & 100 & -- \\
CPS-Prompt & Adam & $10^{-3}$ & cosine & 0 & 8 & 100 & -- \\
KA-Prompt$^{\dagger}$ & Adam & $10^{-3}$ & constant & 0.01 & 8 & 100 & -- \\
DUCT$^{\ddagger}$ & SGD & $10^{-3}$ / 0.1 & constant & $5{\times}10^{-4}$ & -- & -- & classifier retraining (5; LR $10^{-3}$) \\
SLCA & SGD & $10^{-4}$ / $10^{-2}$ & step & $5{\times}10^{-4}$ & -- & -- & classifier alignment (5; LR $10^{-2}$) \\
\bottomrule
\end{tabular}

\end{table*}
\clearpage

\end{document}